\RequirePackage{fix-cm}
\documentclass[smallextended,natbib]{svjour3}
\smartqed
\usepackage{amsmath,amssymb}
\usepackage{graphicx,booktabs,array}
\usepackage{xcolor}
\usepackage{needspace}
\usepackage[colorlinks=true,linkcolor=blue!50!black,citecolor=blue!50!black,urlcolor=blue!50!black]{hyperref}
\usepackage{enumitem}
\usepackage[section]{placeins}
\setlist{nosep,leftmargin=*}
\setcitestyle{authoryear,round}
\journalname{Preprint}

\newcommand{\x}{\mathbf{x}}
\newcommand{\p}{\mathbf{p}}
\newcommand{\e}{\mathbf{e}}
\newcommand{\psw}{\mathbf{p}_{\mathrm{sw}}}
\newcommand{\Wold}{W_{\mathrm{old}}}
\newcommand{\sgn}{\operatorname{sgn}}
\newcommand{\Hset}{\mathcal{H}}
\newcommand{\Tfam}{\mathcal{T}}

\newsavebox{\fitbox}
\newenvironment{fittable}{\begin{lrbox}{\fitbox}}{\end{lrbox}\ifdim\wd\fitbox>\textwidth\resizebox{\textwidth}{!}{\usebox{\fitbox}}\else\usebox{\fitbox}\fi}

\begin{document}

\title{Minimum-Time Escape from the Conic Field of View of a Differential-Drive Pursuer}
\titlerunning{Escape from the Conic Field of View of a Differential-Drive Pursuer}
\author{Ubaldo Ruiz}
\institute{U. Ruiz \at Centro de Investigaci\'on Cient\'ifica y de Educaci\'on Superior de Ensenada (CICESE), Ensenada, Baja California, Mexico\\ \email{uruiz@cicese.edu.mx}}
\date{}

\maketitle

\begin{abstract}
We study minimum-time escape of an omnidirectional evader from the forward conic field of view of a differential-drive pursuer, which can rotate in place but cannot turn at full rate while driving at full speed. The pursuer is modelled as a point, which is exact when its body stays out of its own field of view. For speed ratio $\nu$ and half-angle $\alpha$, straight reversal holds the whole cone for $\nu\le\sin\alpha$, escape is confined to a dart for $\sin\alpha<\nu\le1$, and escape is always possible for $\nu>1$. For $\sin\alpha<\nu\le1$ we construct the solution with Isaacs' characteristics: the usable part of each ray has length $r\nu$, the evader slides along the nonusable ray while the pursuer mixes reversal and rotation, and the barrier is straight. We prove that this escape time is the value in nonanticipative strategies exactly when $\alpha$ is at least a threshold $\alpha^*(\nu)$ given in closed form, with $\alpha^*(1)\approx10.33^\circ$. Below it, an evader sliding along the front axis beats some rotation arcs. We construct a corrected synthesis, which rebuilds the classical one where it fails, and prove that its escape time is the value. In it a curve, an equivocal surface in Isaacs' sense given by an explicit field, leaves the front axis and carries reversal lines that replace those arcs. Level-set computations, including a convergent monotone scheme, and closed-loop play support both syntheses.

\end{abstract}

\section{Introduction}\label{sec:intro}

A directional sensor mounted on a mobile robot observes only part of the plane. To escape surveillance an intruder need not outrun the robot; it only has to leave the sensor's field of view. We study the minimum-time version of this problem for an omnidirectional evader and a differential-drive pursuer carrying a forward cone of half-angle $0<\alpha<\pi/2$ and unbounded range. The evader minimizes the exit time and the pursuer maximizes it.

A differential-drive robot (DDR) commands its two wheel speeds independently. With both bounded by $V_p$, its linear speed $v_p$ and turn rate $\omega_p$ fill the diamond $|v_p|/V_p+|\omega_p|/\Omega_p\le1$, with $\Omega_p=V_p/r$ for wheels a distance $2r$ apart; \citet{balkcom2002} derived the time-optimal paths of this vehicle. The robot can rotate in place, but it trades speed for turn rate. A Reeds--Shepp car \citep{reeds1990} has the opposite trade-off: its velocity set is a bow tie, allowing full speed and full turn rate together, but no rotation in place. A Dubins car, the pursuer of the classical conic surveillance--evasion game of \citet{lewin1979}, cannot reverse. The three pursuers share the length scale $r=V_p/\Omega_p$ (the minimum turning radius for the cars, half the wheel track for the DDR), but their Hamiltonians and characteristics differ.

Our analysis uses Isaacs' characteristics and singular surfaces \citep{isaacs1965,lewin1994}. For the homicidal-chauffeur dynamics of a forward-only car, \citet{patsko2001} computed level sets of the value function of several games, among them one in which the pursuer keeps the evader inside a detection set attached to its velocity, and \citet{patsko2004} built capture sets from families of semipermeable curves and checked them against such computations. The diamond changes the support function of the pursuer's velocity set to $\max(|p_y|,|L|)$, and on a semipermeable curve along which reversal is the pursuer's response the dynamics do not depend on the state, so that curve is straight; this is why the barrier of Section~\ref{sec:synthesis} is straight. Related surveillance games include circular detection regions \citep{dobbie1966,lewin1975}, an isotropic rocket \citep{lewin1989}, two identical cars \citep{greenfeld1987,ruiz2026dga}, an agile pursuer \citep{braun2025} and a fixed-course target \citep{weintraub2023}. Capture and surveillance games between a differential-drive robot and an omnidirectional agent are developed in \citet{ruiz2013,ruiz2016,ruiz2022,saavedra2024}. The same escape game with a Reeds--Shepp pursuer is solved in \citet{ruiz2026rs}, whose structure we follow and compare against. Two ideas we use go back to \citet{lewin1979}: an equivocal surface defined by an ordinary differential equation (their Eq.~(28)), and the observation that holding a singular arc requires knowing the opponent's current control, which their information pattern, state feedback, forbids, so that such arcs must be understood as limits of $\varepsilon$-optimal play by strategies that read only the state.

\citet{ruiz2023} studied the same game with the robot modeled as a disc of radius $r$ that the evader may not enter (its Section~2). Its usable part is the same as ours (its Eqs.~(15)--(16)), so for $\nu\le1$ it lies inside the body and the robot holds the evader by rotating in place (its Section~4); for $\nu>1$ that work constructs a synthesis from the necessary conditions of Isaacs' method (its Section~3), with five singular surfaces: an evader's dispersal surface on the front axis, an evader's state-constraint surface on the body, a pursuer's equivocal surface, a pursuer's dispersal surface and a pursuer's state-constraint surface on the boundary of the cone. The equivocal surface is integrated numerically, with the costate on one side obtained by numerical root finding (its Section~6.5), and no verification theorem is given. Here the pursuer is a point, as in \citet{lewin1979} and \citet{ruiz2026rs}, so the case $\nu\le1$ is no longer trivial, and it is the case we solve. The point model is exact for a robot whose body stays out of its own field of view, for example one whose body lies behind its drive axle (Section~\ref{sec:formulation}). A camera mounted ahead of the axle shortens the usable part of each ray and changes the game near the apex (Section~\ref{sec:formulation}). Two parts of our solution have counterparts in \citet{ruiz2023}: the sliding arc plays the role of its pursuer's state-constraint surface, and the curve $\Gamma$ of Section~\ref{sec:corrected} is an equivocal surface of the same kind as its pursuer's equivocal surface (Remark~\ref{rem:equivocal}); here the right-hand side of its defining equation is explicit up to the label of a rotation arc, which solves one scalar equation.

\paragraph{Contributions} Our main result is a verified solution for a point pursuer in the slower and equal-speed regime, with a sharp threshold at which the classical synthesis fails and a corrected construction below it. The game-of-kind thresholds, the terminal analysis, the sliding law of the diamond \citep{ruiz2023} and the use of equivocal surfaces are not new; the straight barrier, the threshold $\alpha^*(\nu)$, the corrected construction and the verification are. In normalized units ($r=1$, times in units of $1/\Omega_p$) the game depends on $\nu=V_e/V_p$ and $\alpha$. Let $\mu=\arccos\nu$.
\begin{enumerate}[label=(\roman*)]
\item \emph{Game of kind} (Proposition~\ref{prop:kind}). Straight reversal holds the whole cone for $\nu\le\sin\alpha$; for $\sin\alpha<\nu\le1$ escape is confined to a dart; for $\nu>1$ escape is possible from every state. The thresholds are those of the Reeds--Shepp game.
\item \emph{Synthesis for $\sin\alpha<\nu\le1$} (Section~\ref{sec:synthesis}). The usable part of each ray has length $\nu$, independent of $\alpha$. Its end point $B$ is not the start of a barrier: the characteristic from $B$ leaves the cone at once. Instead the evader slides along the nonusable ray, from a point $Q_c$ to a point $B^*$, while the pursuer mixes reversal and rotation on an edge of the diamond and the evader aims at the pursuer's near wheel. The barrier is the pair of straight segments from $B^*_\pm$ at angle $\mu$, meeting at $c=(0,\cot(\alpha+\mu))$. The escape time $W$ is finite on the dart and tends to infinity at the barrier, logarithmically for $\nu<1$ and like the reciprocal of the distance for $\nu=1$.
\item \emph{Value and its threshold} (Theorem~\ref{thm:value}, Proposition~\ref{prop:sharp}). $W$ is the value of the game in nonanticipative strategies at every state, for either information pattern, exactly when $\alpha\ge\alpha^*(\nu)$, where $\sin\theta^*=\nu\cos^2\theta^*$ and $\alpha^*=\theta^*-\sin\theta^*\cos\theta^*$. Unlike the Reeds--Shepp game, there is no information-pattern gap at the corner $c$, because a single control, straight reversal, holds both barrier faces.
\item \emph{Corrected synthesis below the threshold} (Proposition~\ref{prop:corrected}, Lemma~\ref{lem:gamma}, Theorem~\ref{thm:corrected}). For $\alpha<\alpha^*(\nu)$ some rotation arcs reach the front axis with an escape time that an evader sliding along the axis can beat. The \emph{corrected synthesis} is the classical one rebuilt there. It keeps the classical feedbacks except in a strip between the front axis and a new curve $\Gamma$, where reversal lines replace the rotation arcs; and when $\Gamma$ reaches the ray before the old switch curve, the sliding arc starts at the end point of $\Gamma$, which lowers the escape time along the ray and its tributaries. $\Gamma$ leaves the axis tangentially at the lowest failing crossing, and along the reversal lines that leave it the evader aims at the pursuer's near wheel; it is an equivocal surface in the sense of \citet{isaacs1965}. The properties of $\Gamma$ used in the proof follow from closed-form identities and one inequality, and the corrected escape time is the value.
\item \emph{Numerical evidence} (Section~\ref{sec:numerics}). On the whole cone, a high-order level-set solver that uses no characteristic information agrees with $W$, with errors that decrease under refinement. Below the threshold, Richardson-extrapolated estimates from a monotone first-order scheme, run on the whole dart with no data from either synthesis, lie within about $3\times10^{-3}$ of the corrected synthesis at the tested points; the finite-grid errors are larger. Where $\Gamma$ reaches the ray the classical synthesis lies $4\times10^{-3}$ to $3\times10^{-2}$ higher at those points; where $\Gamma$ reaches the switch curve the high-order solver's gap to the corrected synthesis halves under refinement while its gap to the classical one does not. Closed-loop play with the exact feedbacks finds no pursuer that holds the evader longer. These computations are evidence, not proof.
\end{enumerate}

For $\nu>1$ the escape time is finite everywhere, but, as for the Reeds--Shepp pursuer, its synthesis requires other arguments and is not treated here.

Sections~\ref{sec:formulation}--\ref{sec:kind} formulate the game, derive its characteristics and settle the game of kind. Section~\ref{sec:synthesis} constructs the synthesis for $\sin\alpha<\nu\le1$, Section~\ref{sec:value} states the value theorem and its threshold, and Section~\ref{sec:corrected} constructs and verifies the corrected synthesis below the threshold. Section~\ref{sec:numerics} compares both with an independent numerical solution, and Section~\ref{sec:comparison} compares the three pursuers. The proofs are in Appendices~\ref{app:value} and~\ref{app:corrected}.

\section{Problem formulation}\label{sec:formulation}

\paragraph{Players} The pursuer has configuration $(X_p,Y_p,\theta_p)$ and kinematics
\begin{equation}\label{eq:ddr}
\dot X_p=v_p\cos\theta_p,\qquad \dot Y_p=v_p\sin\theta_p,\qquad \dot\theta_p=\omega_p,\qquad \frac{|v_p|}{V_p}+\frac{|\omega_p|}{\Omega_p}\le1 .
\end{equation}
For a differential drive with wheel speeds bounded by $V_p$ and wheels a distance $2r$ apart, $\Omega_p=V_p/r$ \citep{balkcom2002}. The evader is omnidirectional, $\dot{\mathbf p}_e=\mathbf u_e$ with $\|\mathbf u_e\|\le V_e$, and $\nu=V_e/V_p\in(0,\infty)$. So $r=V_p/\Omega_p$, half the wheel track. The pursuer is modelled as a point: the evader may come arbitrarily close to it, and the point $(1,0)$ that appears below as the evader's aim, the contact point of the right wheel in the pursuer's frame, is a reference point of this collision-permitting idealization, not an obstacle. The paragraph on robot bodies below says for which robots this idealization is exact and when a body ends the game in the pursuer's favour; \citet{ruiz2023} treats the model in which the evader may not enter a disc-shaped body.

\paragraph{Reduced frame} In the frame attached to the pursuer, with the $y$-axis along its heading and the $x$-axis pointing to its right, the evader's position $\x=(x,y)$ obeys
\begin{equation}\label{eq:reduced}
\dot x=u_x+\omega_p y,\qquad \dot y=u_y-v_p-\omega_p x,\qquad \|\mathbf u\|\le V_e,
\end{equation}
exactly as for the Reeds--Shepp pursuer \citep{ruiz2026rs}; only the set of admissible $(v_p,\omega_p)$ changes. With $\rho=\|\x\|$ and the bearing $\varphi$ measured clockwise from the heading, $\dot\rho=u_r-v_p\cos\varphi$ and $\rho\dot\varphi=u_\varphi+\omega_p\rho+v_p\sin\varphi$.

\paragraph{Cone, payoff and values} The field of view is the closed convex cone $K=\{|\varphi|\le\alpha\}\cup\{0\}$, with boundary rays $M_\pm$. The game ends at the first strict exit, $t_f=\inf\{t\ge0:\x(t)\notin K\}$, with $t_f=+\infty$ if this never happens, and the payoff is $J=t_f$. Contact with a ray does not end the game. Controls are measurable functions. A strategy of one player is a nonanticipative map from the opponent's controls to its own \citep{elliott1972,bardi1997}, and no observation delay is imposed. With $S_E$ and $S_P$ the strategy sets,
\[
V_E(\x)=\inf_{A\in S_E}\sup_{a}J\bigl(A[a],a\bigr),\qquad V_P(\x)=\sup_{B\in S_P}\inf_{u}J\bigl(u,B[u]\bigr),
\]
in which the evader or the pursuer, respectively, reacts to the opponent's control. The holding region is $\Hset=\{V_P=+\infty\}$.

\paragraph{Normalized units} Since $K$ is a cone, measuring lengths in units of $r$ and times in units of $1/\Omega_p$ gives the same game with $V_p=\Omega_p=r=1$ and $V_e=\nu$. From now on we use these units. The pursuer's control is $a=(v,\omega)$ in the diamond $Q=\{|v|+|\omega|\le1\}$, and \eqref{eq:reduced} reads $\dot\x=\mathbf u+w_a(\x)$ with
\begin{equation}\label{eq:wa}
w_a(\x)=v\,(0,-1)+\omega\,(y,-x).
\end{equation}

\begin{table}[tbp]
\centering\small
\caption{Main notation, in normalized units ($r=1$, times in units of $1/\Omega_p$).}\label{tab:notation}
\begin{tabular}{@{}p{0.27\textwidth}p{0.66\textwidth}@{}}
\toprule
$\nu$, $\alpha$, $\mu$ & speed ratio, cone half-angle, $\mu=\arccos\nu$\\
$K$, $\rho$, $\e_r$, $\ell$, $\rho_\parallel$ & cone; radial distance $\|\x\|$ (on a ray, the distance from the apex); unit vector of the right ray; signed distance to it; projection on it\\
$\p$, $\beta$, $L$, $\sigma$, $H$ & costate; evader heading; $p_xy-p_yx$; switching function $|p_y|-|L|$ (up to $\|\p\|$); Hamiltonian\\
$T$, $R$, $w_a$ & reversal and rotation toward the evader; pursuer's contribution to $\dot\x$\\
$B$, $Q_c$, $B^*$, $c$ & end of the usable part ($\rho=\nu$); start and end of the sliding arc; corner of the barrier on the axis\\
$\mathcal D$, $\Hset$ & dart (escape region) and holding region\\
$\rho_f$, $\theta$, $\tau$, $\tau_s$, $P_s$ & label of a primary (its end on the usable part), costate angle on a rotation arc, retrograde time, switch time, switch point\\
$W$, $W_N$, $f$ & escape time of the synthesis; its values on the sliding arc; sliding rate along the ray\\
$\vartheta$, $\psw$ & angle seen from the wheel point $(1,0)$; costate of a line aimed at that point, \eqref{eq:psw}\\
$\chi(y)$, $b$, $\alpha^*$, $\alpha_A$ & axis-test quantity (the axial-chase speed where that chase is admissible); $\partial_yW$ at an axis crossing; thresholds of (A$'$) and (A)\\
$U$, $V$, $\widetilde W$ & old escape time continued; values on the reversal lines; corrected escape time\\
$\Gamma$, $\xi$, $J$, $Z$, $E$, $G$ & new curve and its arclength; its start on the axis; its end on the switch curve or on the ray; generating curve\\
$\Delta\p$, $\delta$, $d$, $\Lambda$, $\Lambda_s$ & $\psw-\nabla U$; $\vartheta-\theta$; distance to $(1,0)$; $1/(\nu-\rho_f)$; $1/(\nu-\sin\vartheta)$\\
$\mathbf d_\Gamma$, $\bar y$, $\Tfam$ & direction of a reversal line; height where it lands on the axis; union of these lines\\
$h$, $\varepsilon$, $\eta$, $j$, $F$ & sampling step; layer width; neighbourhood width; branch label; bound on $\|\dot\x\|$\\
\bottomrule
\end{tabular}
\end{table}

\paragraph{Notation} On the right ray let $\ell(\x)=x\cos\alpha-y\sin\alpha$ (so $K\subset\{\ell\le0\}$), $\rho_\parallel(\x)=x\sin\alpha+y\cos\alpha$, $\e_r=(\sin\alpha,\cos\alpha)$ and $\mathbf n_{\rm out}=(\cos\alpha,-\sin\alpha)$. We write $\e(\phi)=(-\cos\phi,\sin\phi)$, and $\mu=\arccos\nu$ when $\nu\le1$. Everything on the left is the mirror image under $x\mapsto-x$. Table~\ref{tab:notation} collects the main symbols.

\paragraph{Robot bodies} Let the robot occupy a closed region $\mathcal O$, fixed in the pursuer's frame, that the evader may not enter. Two cases are settled directly; in general a body inside $K$ can also block the evader's paths, and we do not treat that game.

(i) If $\mathcal O\cap K\subset\{0\}$, every result of this paper holds on $K\setminus\{0\}$ as stated. For $\nu\le\sin\alpha$ this is immediate: the constraint only removes evader controls, and straight reversal still holds the cone (Proposition~\ref{prop:kind}(a)). For $\nu>\sin\alpha$, until the game ends the evader is in $K$, so it can meet the robot only at the apex, and it never has to go there. From a point of $K$ with $x\ge0$ and $\rho\le\varrho$, the constant control $\mathbf u=\nu\,\mathbf n_{\rm out}$ gives $\dot\ell=\nu+v\sin\alpha+\omega\rho_\parallel\ge\nu-\max\{\sin\alpha,\rho_\parallel\}$, so the state leaves $K$ within time $C\varrho$, and $\dot x=\nu\cos\alpha+\omega y\ge\nu\cos\alpha-y>0$ meanwhile, so it never reaches the apex. An evader strategy of the proofs, switched to this control at the first sampling time with $\rho\le\varrho$ (where $h\ll\varrho$), therefore avoids the apex and loses at most $C\varrho$; the pursuer's guarantees hold as they stand, because the constraint only removes evader controls. Such a robot is one whose body lies behind its drive axle, with the camera on the axle midpoint and wheels small enough to stay outside $K$.

(ii) If the robot is a disc of radius $R\ge\nu$ centred at the apex, the evader never escapes. Let the pursuer turn in place with $\omega=-\min\{1,2|\varphi|/\alpha\}\operatorname{sgn}\varphi$, a Lipschitz feedback. Since $\rho\ge R\ge\nu$ along the play, $\dot\varphi=u_\varphi/\rho+\omega$ gives $\tfrac{d}{dt}|\varphi|\le\nu/\rho-1\le0$ whenever $|\varphi|\ge\alpha/2$, so $|\varphi|\le\max\{|\varphi(0)|,\alpha/2\}\le\alpha$ for all time. The robot does not move, so the body never sweeps toward the evader. A disc-shaped robot centred on its axle has $R\ge1$, since its wheels are at distance $1$ from the centre; for $\nu\le1$, which covers every case computed in this paper, it holds the evader forever, as in \citet[Section~4]{ruiz2023}.

If $R<\nu$, the stretch $R<\rho<\nu$ of the rays stays usable and escape remains possible, but the constraint is active and the solution here does not apply; for $R=1$ and $\nu>1$ this is the game of \citet{ruiz2023}.

\paragraph{Camera position} The apex of $K$ is the midpoint of the axle, the point about which the pursuer turns. If the camera sits a distance $a>0$ ahead of it, the field of view in the pursuer's frame is $K_a=(0,a)+K$, while \eqref{eq:wa} is unchanged. At the point $(\rho\sin\alpha,\,a+\rho\cos\alpha)$ of the right ray of $K_a$, $\mathbf n_{\rm out}\cdot w_a=v\sin\alpha+\omega(\rho+a\cos\alpha)$, which does not involve the evader's control, so under either information pattern the evader can force an exit there exactly when $\nu>\max\{\sin\alpha,\rho+a\cos\alpha\}$: the usable part of each open ray shrinks from $\rho<\nu$ to $\rho<\nu-a\cos\alpha$, and it is empty when $a\cos\alpha\ge\nu$. At the apex of $K_a$, a corner, the answer depends on the speed ratio and the offset. If $\nu\le\sin\alpha$, straight reversal moves the state along a direction of $K$ whatever the evader does, so it keeps every state of $K_a$ in $K_a$ for every $a$, and both values are infinite. Assume $\nu>\sin\alpha$ from here on. If $a\cos\alpha<\nu$, the constant control $\mathbf u=\nu\,\mathbf n_{\rm out}$ gives $\dot\ell\ge\nu-\max\{\sin\alpha,a\cos\alpha\}>0$ at the apex against every pursuer control, so the evader leaves at once and both values vanish there. For a larger offset the answer can depend on who reacts. At the apex the pursuer's contribution is $(a\omega,-v)$, which moves both rays sideways together. If the pursuer commits first and the evader reacts, as in $V_E$, turning helps against an exit through one ray as much as it hurts against the other, so the pursuer's best control is straight reversal, and the evader still leaves at the outward rate $\nu-\sin\alpha>0$: the apex is usable. If the pursuer reacts, as in $V_P$, it can play $\omega=-u_x/y$ and $v=-(1-|u_x|/y)$, which keep $x=0$ and give $\dot y\ge1-\nu\sqrt{1+y^{-2}}$; when $\nu<1$ and $a>\nu/\sqrt{1-\nu^2}$ this is positive for $y\ge a$, so an evader at the apex stays on the axis inside $K_a$ for ever. So for $\sin\alpha<\nu<1$ a large enough offset splits the two values at the apex. For $\nu<1$ and $\nu/\cos\alpha\le a\le\nu/\sqrt{1-\nu^2}$, and for $\nu=1$ and $a\ge1/\cos\alpha$, we leave the apex open, and we do not solve the game with an offset camera here.

\paragraph{Sample-and-hold} In the proofs a player holds a control on $[kh,(k+1)h)$, chosen from $\x_k=\x(kh)$ and, for the evader, from a finite memory (a branch label and a terminal flag). Paired with any nonanticipative strategy $\beta$ of the opponent, this defines exactly one play. Suppose the play is defined on $[0,kh]$. The holder's control on $[kh,(k+1)h)$ is the constant chosen from $\x_k$ and the memory, so its control on $[0,(k+1)h)$ is fixed; by nonanticipativity $\beta$ then fixes the opponent's control on $[0,(k+1)h)$, whatever the holder does later, and on $[0,kh)$ this is the control already used. Both controls are measurable and the dynamics are affine in $\x$, so the state on $[kh,(k+1)h]$ is the unique Carath\'eodory solution from $\x_k$. Induction over $k$ defines the play up to $t_f$. Constants $C,C_1,\dots$ depend on $\nu$, $\alpha$ and the sublevel bound named in each statement, never on $h$.

\section{Usable part, Hamiltonian and primary characteristics}\label{sec:characteristics}

\paragraph{Usable part} On the right ray the evader can force an immediate exit where
\[
\max_{\|\mathbf u\|\le\nu}\ \min_{a\in Q}\ \dot\ell=\nu-\max(\sin\alpha,\rho)>0 .
\]
The usable part is therefore $\{\rho\,\e_r:0<\rho<\nu\}$, nonempty exactly when $\nu>\sin\alpha$, and its end point is $B=\nu\,\e_r$. Its length does not depend on $\alpha$, whereas for the Reeds--Shepp pursuer it is $\nu-\sin\alpha$. The apex is usable under the same condition, because at $\x=0$ the turning terms vanish and $\dot\ell\ge\nu-\sin\alpha$. On the usable part the pursuer's terminal control is straight reversal for $\rho<\sin\alpha$ and rotation in place toward the evader for $\sin\alpha<\rho<\nu$. On the nonusable part $\rho>\nu$, rotation in place pushes the evader inward against every evader control, since $\rho\dot\varphi\le\nu-\rho<0$.

\paragraph{Hamiltonian} A linear function on the diamond is largest at a vertex, so the Hamiltonian of the minimum-time game is
\begin{equation}\label{eq:H}
H(\x,\p)=1-\nu\|\p\|+\max\bigl(|p_y|,\,|L(\x,\p)|\bigr),\qquad L(\x,\p)=p_xy-p_yx ,
\end{equation}
and a smooth escape time solves $H(\x,\nabla W)=0$. We write $\Phi(\x,\p,a)=\p\cdot w_a(\x)=-vp_y+\omega L$ and $\sigma(\x,\p)=|p_y|-|L|$. The pursuer's saddle control is one of two vertices:
\begin{itemize}
\item $T$, straight translation, $(v,\omega)=(-\sgn p_y,0)$, when $\sigma>0$ (full reversal near the target);
\item $R$, rotation in place toward the evader, $(v,\omega)=(0,\sgn L)$, when $\sigma<0$.
\end{itemize}
Writing $\p=-\|\p\|(\sin\beta,\cos\beta)$, with $\beta$ the evader's heading, and $\psi=y\sin\beta-x\cos\beta$, the switching function is $\sigma=|\cos\beta|-|\psi|$ up to the factor $\|\p\|$, and along every characteristic, in retrograde time,
\[
\sigma'=-\sgn(\cos\beta)\,\sgn(\psi)\,\sin\beta ,
\]
whatever mix of $T$ and $R$ the pursuer uses on the diamond's edge. Let $\nu\le1$. If $\sin\beta=0$, then $\p=(0,p_y)$, $\sigma=\|\p\|(1-|x|)$ vanishes only on $|x|=1$, and there $H=1+(1-\nu)|p_y|>0$; so on $H=0$, $\sigma=0$ forces $\sin\beta\ne0$ and $\sigma'\ne0$. Hence $\sigma$ cannot stay at zero on an interval: for $\nu\le1$ no regular characteristic, with a classical costate on $H=0$, has an interior singular arc, and every switch between $T$ and $R$ along one is a transition. This does not exclude motion along a singular curve such as the equivocal surface $\Gamma$ of Section~\ref{sec:corrected}. For $\nu>1$ this fails: on the line $x=1$ the costate $\p=(0,-1/(\nu-1))$ has $H=0$ and $\sigma=0$, and with the pursuer driving forward and the evader moving straight ahead the state runs along the line, so singular arcs must be expected in the faster-evader game. On $T$ arcs $\p$ is constant and the path is a straight line; on $R$ arcs $\psi$ is constant.

\paragraph{Primaries} The primaries start on the usable part and are written in retrograde time $\tau$, with label $\rho_f$ (the distance of the starting point from the apex) and $\theta=\alpha+\tau$.
\begin{itemize}
\item \emph{Reversal primaries}, $0<\rho_f\le\sin\alpha$: the pursuer reverses straight and the evader runs along the outward normal of the ray, so
\[
\Pi_T(\rho_f,\tau)=\rho_f\e_r+\tau(-\nu\cos\alpha,\nu\sin\alpha-1),\qquad W=\tau=\frac{y\sin\alpha-x\cos\alpha}{\nu-\sin\alpha}.
\]
\item \emph{Rotation arcs}, $\sin\alpha<\rho_f<\nu$: the pursuer spins in place and in the ground frame the evader runs a straight line tangent to the circle of radius $\rho_f$ about the pursuer:
\begin{equation}\label{eq:PiR}
\begin{gathered}\Pi_R(\rho_f,\tau)=\rho_f(\sin\theta,\cos\theta)+\nu\tau(-\cos\theta,\sin\theta),\\ W=\tau,\qquad \nabla W=\frac{\e(\theta)}{\nu-\rho_f}.\end{gathered}
\end{equation}
The escape time on these arcs is the first positive root of $x\cos(\alpha+\tau)-y\sin(\alpha+\tau)+\nu\tau=0$, with $\rho_f=x\sin\theta+y\cos\theta$, and the map $(\rho_f,\tau)\mapsto\x$ has Jacobian $\nu-\rho_f>0$.
\item \emph{Switch to reversal}: a rotation arc switches to straight reversal when $\sin\theta=\rho_f$, at $\tau_s=\arcsin\rho_f-\alpha$. After the switch the evader keeps the heading $\nu(\sqrt{1-\rho_f^2},-\rho_f)$ and the path is the straight segment $\Pi_{RT}(\rho_f,s)=P_s(\rho_f)+s\,(-\nu q,\nu\rho_f-1)$, $q=\sqrt{1-\rho_f^2}$, with $W=\tau_s+s$, until it meets its mirror image on the front axis.
\item \emph{Re-exit and the critical primary}: a rotation arc with $\rho_f$ close to $\nu$ leaves $K$ again through the nonusable part before it switches, at the retrograde time $\tau_e$ with $\nu\tau_e\cos\tau_e=\rho_f\sin\tau_e$ and radius $\rho_e=\rho_f/\cos\tau_e$. The \emph{critical primary} is the one whose switch and re-exit coincide; its retrograde time $\tau_c$ solves $\nu\tau\cos\tau=\sin(\alpha+\tau)\sin\tau$, and
\[
\rho_{f,c}=\sin(\alpha+\tau_c),\qquad \rho_c=\frac{\sin(\alpha+\tau_c)}{\cos\tau_c},\qquad Q_c=\rho_c\,\e_r,\qquad W(Q_c)=\tau_c .
\]
The rotation arcs with $\rho_{f,c}<\rho_f<\nu$ fill the lens between the critical arc and the segment $BQ_c$ of the ray.
\item \emph{The characteristic from $B$ leaves $K$}: the limit $\rho_f\to\nu$ is the involute $\x=\nu(\sin\theta-\tau\cos\theta,\cos\theta+\tau\sin\theta)$, for which $\ell=\nu(\sin\tau-\tau\cos\tau)\approx\nu\tau^3/3$. Since $\sin\tau-\tau\cos\tau>0$ for $0<\tau<4.49$, a range that contains every admissible $\tau\le\pi/2-\alpha$, the involute lies outside $K$, so no barrier starts at $B$. In the Reeds--Shepp game the same characteristic enters $K$ and becomes the barrier.
\end{itemize}

\section{Game of kind}\label{sec:kind}

\begin{proposition}[Game of kind]\label{prop:kind}
Let $0<\alpha<\pi/2$.
\begin{enumerate}[label=(\alph*)]
\item If $\nu\le\sin\alpha$, then $\Hset=K$: straight reversal $(v,\omega)=(-1,0)$ keeps every trajectory that starts in $K$ inside $K$, whatever the evader does, so $V_E=V_P=+\infty$ on $K$.
\item If $\sin\alpha<\nu\le1$, then $\emptyset\ne\Hset\ne K$. For $Y>\nu\cot\alpha$ and $0<\epsilon<Y\tan\alpha-\nu$, the Lipschitz feedback that moves on the reversal--rotation edge of the diamond with rotation weight $s_\epsilon(x)=\min\{1,(|x|-\nu)_+/\epsilon\}$, rotating toward the evader's side, keeps $K\cap\{y>Y\}$ invariant.
\item If $\nu>1$, then $\Hset=\emptyset$: for every $\varepsilon>0$ the evader has a strategy that guarantees $t_f\le\rho/(\nu-1)+\varepsilon$ against every pursuer control, and $V_E$, $V_P$ are finite on $K$.
\end{enumerate}
\end{proposition}

\begin{proof}
(a) Under $(v,\omega)=(-1,0)$, $\dot\x=\mathbf u+(0,1)$. The disk of radius $\nu$ about $(0,1)$ lies in $K$, because the distance from $(0,1)$ to either ray is $\sin\alpha\ge\nu$. Hence $\dot\x(t)\in K$ for almost every $t$, and $\x(t)=\x(0)+\int_0^t\dot\x\in K$ because $K$ is a closed convex cone.

(b) The feedback is Lipschitz in the state, so against every measurable evader control the closed loop has a unique solution, and the feedback defines a nonanticipative strategy. With weight $s=s_\epsilon(x)$, $\dot y=u_y+(1-s)+s|x|\ge1-\nu-s(1-|x|)$. If $s=0$ this is at least $1-\nu\ge0$; if $s>0$ then $|x|>\nu$, and $1-s(1-|x|)\ge\min\{1,|x|\}\ge\nu$. So $\dot y\ge0$ and $y$ never decreases. On the rays above height $Y$, $|x|=y\tan\alpha>\nu+\epsilon$, so $s=1$: the pursuer rotates in place, and there $\rho>\nu/\sin\alpha>\nu$, so $\rho\dot\varphi\le\nu-\rho<0$ pushes the evader inward. Hence $K\cap\{y>Y\}$ is invariant, and $\Hset\ne\emptyset$. A discontinuous relay between reversal and rotation at $|x|=\nu$ would do the same in the Filippov sense, but it can slide along $|x|=\nu$; the continuous weight avoids that question. Since $\nu>\sin\alpha$, the usable part is nonempty, and from a point of it the evader exits at once, so $\Hset\ne K$.

(c) At the apex the evader exits at once. Otherwise fix $\delta\in(0,\rho)$ with $\delta<\nu-1$. While $\rho>\delta$, let the evader play $\mathbf u=-\nu\,\e_r(\x)$, so that $\dot\rho=-\nu-v\cos\varphi\le-(\nu-1)$; $\rho$ reaches $\delta$ within $\rho/(\nu-1)$ unless the state leaves $K$ earlier. From then on let it play $\mathbf u=(0,-\nu)$. While the state stays in $K$, $\dot\rho=-(\nu+v)\cos\varphi\le-(\nu-1)\cos\alpha<0$, so $\rho\le\delta$ and $|x|\le\delta$, and therefore $\dot y=-\nu-v-\omega x\le-(\nu-1)+\delta<0$. Since $y\le\delta$ at the start of this phase, the state leaves $K$ within $\delta/(\nu-1-\delta)$. Choosing $\delta$ small gives the bound. Only $|v|\le1$ and $|\omega|\le1$ were used, which the diamond satisfies. In the first phase, holding $-\nu\e_r(\x(kh))$ on $[kh,(k+1)h)$ changes the bearing by $O(h/\delta)$ while $\rho\ge\delta$, so the sampled evader, paired with an arbitrary pursuer strategy, gives the same bound up to $\varepsilon$ for small $h$; hence also $V_P<+\infty$.
\end{proof}

\begin{figure}[htbp]
\centering\includegraphics[width=\textwidth]{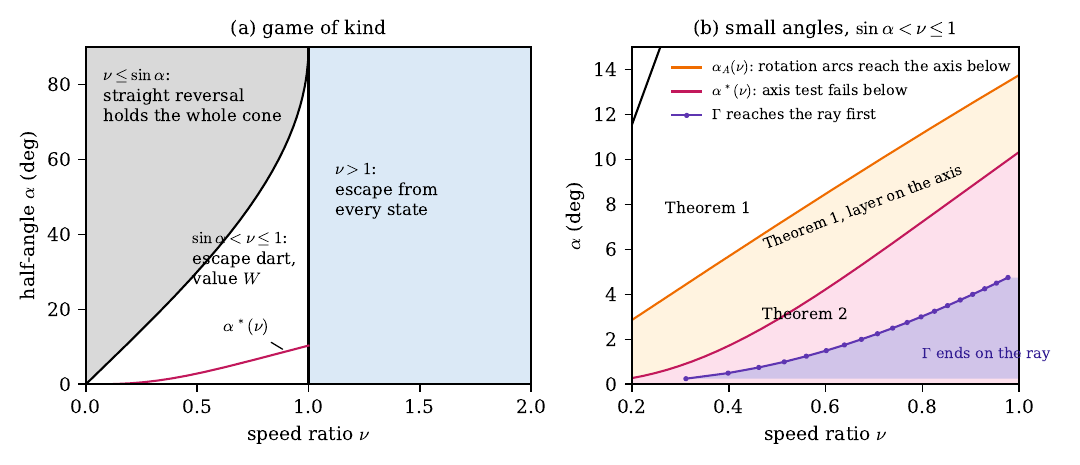}
\caption{(a) Game of kind in the $(\nu,\alpha)$ plane (Proposition~\ref{prop:kind}). (b) Small angles within $\sin\alpha<\nu\le1$; the black line at the top left is $\nu=\sin\alpha$. Above $\alpha_A(\nu)$ no rotation arc reaches the front axis before it switches; between $\alpha^*(\nu)$ and $\alpha_A(\nu)$ some do, and Theorem~\ref{thm:value} still holds with a layer feedback on the axis; below $\alpha^*(\nu)$ the classical synthesis fails and Theorem~\ref{thm:corrected} gives the value. In the shaded region at the bottom right the curve $\Gamma$ of Section~\ref{sec:corrected} reaches the ray before the old switch curve; its boundary was computed for $0.25^\circ\le\alpha\le4.75^\circ$.}\label{fig:kind}
\end{figure}

For $\nu=1$ the bound of (b) is the exact boundary of $\Hset$, which is then $K\cap\{y\ge\cot\alpha\}$; for $\nu<1$ the exact holding region of Section~\ref{sec:synthesis} reaches lower, since $\cot(\alpha+\mu)<\nu\cot\alpha$. Figure~\ref{fig:kind}(a) shows the three cases.

\section{Synthesis for the slower or equally fast evader}\label{sec:synthesis}

Throughout this section $\sin\alpha<\nu\le1$.

\paragraph{Sliding arc on the nonusable part} Between $Q_c$ and a point $B^*$ farther out, the evader slides inward along the nonusable ray and the pursuer keeps it exactly on the ray. The pursuer moves along one edge of the diamond,
\[
(v,\omega)=\bigl(-(1-s),-s\bigr),\qquad s=\frac{u_\varphi-\sin\alpha}{\rho-\sin\alpha},
\]
the smallest mix toward rotation that stops the exit, and the evader aims straight at the point $(1,0)$, the pursuer's wheel on the evader's side. With $d_w(\rho)=\sqrt{\rho^2-2\rho\sin\alpha+1}=\|\rho\e_r-(1,0)\|$, its speed along the ray is
\begin{equation}\label{eq:slide}
\dot\rho=f(\rho)=\frac{\rho\cos\alpha-\nu d_w(\rho)}{\rho-\sin\alpha}=\frac{\cos\delta_S-\nu}{\cos(\alpha+\delta_S)},\qquad \rho=\frac{\cos\delta_S}{\sin(\alpha+\delta_S)} ,
\end{equation}
where $\alpha+\delta_S$ is the angle at $\rho\e_r$ between the directions to the apex and to $(1,0)$, so that $\tan(\alpha+\delta_S)=\cos\alpha/(\rho-\sin\alpha)$. The angle $\delta_S$ decreases as $\rho$ grows and equals $\mu$ at the point $\rho^*$ below, so $f<0$ on the whole nonusable ray below $\rho^*$.

This motion fits the characteristic equations. For $\x$ with $x<1$ let $\vartheta(\x)=\operatorname{atan2}(y,1-x)$, the angle at the wheel point $(1,0)$ between the direction to $\x$ and the negative $x$-axis, so that $\tan\vartheta=y/(1-x)$ and $\vartheta\in(0,\pi/2)$ for $y>0$; set
\begin{equation}\label{eq:psw}
\psw(\x)=\frac{\e(\vartheta)}{\nu-\sin\vartheta} .
\end{equation}
At every $\x$ with $\sin\vartheta<\nu$ this costate satisfies $\sigma(\x,\psw)=0$ and $H(\x,\psw)=0$, because $x\sin\vartheta+y\cos\vartheta=\sin\vartheta$, and the evader's saddle heading $-\psw/\|\psw\|$ points at $(1,0)$. On the ray, $\psw(\rho\e_r)\cdot\e_r=\cos(\alpha+\delta_S)/(\nu-\cos\delta_S)=-1/f(\rho)$: $\psw$ is the sliding costate, and $-1/f$ is the slope of $W$ along the ray. The critical primary reaches $Q_c$ exactly at its own switch, where $\sigma=0$, so it carries the same costate; $\rho_{f,c}=\rho_c\cos\tau_c$ is this matching condition. So the sliding arc starts at $Q_c$ with $W=\tau_c$:
\begin{equation}\label{eq:WN}
W_N(\rho)=\tau_c+\int_{\rho_c}^{\rho}\frac{\varsigma-\sin\alpha}{\nu d_w(\varsigma)-\varsigma\cos\alpha}\,d\varsigma ,\qquad \rho_c\le\rho<\rho^* .
\end{equation}
With $w=(\rho-\sin\alpha+d_w)/\cos\alpha$ the integrand is rational in $w$, and $W_N$ is a rational term plus three logarithms; at $\nu=\cos\alpha$ one quadratic factor degenerates to a linear one and the same computation gives the limit.

Between $B$ and $Q_c$ the pursuer does not let the evader slide: it rotates purely, which pushes the evader inside, and the evader exits along a re-exiting rotation arc. In costate terms, $\sigma<0$ on the lens below $Q_c$ and $\sigma=0$ on the sliding arc.

\paragraph{Where sliding stops} The sliding speed vanishes where $\nu d_w=\rho\cos\alpha$, which on the ray is
\[
\rho^*=\frac{\nu}{\sin(\alpha+\mu)},\qquad B^*=\rho^*\e_r .
\]
For $\nu<1$ the zero is simple and $W_N$ grows logarithmically,
\[
W_N(\rho)\approx\frac1\kappa\ln\frac{1}{\rho^*-\rho},\qquad \kappa=\frac{\sin\mu\,\sin^2(\alpha+\mu)}{\cos\alpha\,\cos(\alpha+\mu)} ;
\]
for $\nu=1$ the zero is double, at $\rho^*=1/\sin\alpha$, and $W_N$ grows like $1/(\rho^*-\rho)$.

\paragraph{Tributaries} From each point $Q(\rho)=\rho\e_r$ of the sliding arc a straight-reversal line runs back into the cone, carrying the constant costate $\psw(Q(\rho))$; along it the evader keeps the heading it will have on arrival, aimed at $(1,0)$ from $Q(\rho)$. The state $s$ time units before arrival is
\begin{equation}\label{eq:trib}
\x=Q(\rho)+s\,(-\nu\sin\delta_S,\ \nu\cos\delta_S-1),\qquad W(\x)=W_N(\rho)+s ,
\end{equation}
up to the front axis, where the line meets its mirror image. The tributary from $Q_c$ is the straight continuation of the critical primary.

\paragraph{Barrier and holding region} The barrier is the tributary from $B^*$ itself. There $\delta_S=\mu$: the evader runs at angle $\mu$ from straight down while the pursuer reverses, and the state moves along a straight segment inclined at $\mu$ to the $x$-axis, which reaches the front axis at
\begin{equation}\label{eq:H-region}
c=\bigl(0,\cot(\alpha+\mu)\bigr),\qquad \Hset=K\cap\bigl\{y\ge\cot(\alpha+\mu)+|x|\tan\mu\bigr\}.
\end{equation}
The barrier's normal into $\Hset$ is $\mathbf n=(\mp\sin\mu,\cos\mu)$, and under straight reversal $\mathbf n\cdot\dot\x=\mathbf n\cdot\mathbf u+\cos\mu\ge-\nu+\nu=0$ against every evader control, so the evader cannot cross either barrier line while the pursuer reverses. At $c$ both barrier faces are held by the same control, straight reversal; at $B^*$ the barrier meets the nonusable ray, and the mixed control $(-(1-s),-s)$ with $(\nu-\sin\alpha)/(\rho^*-\sin\alpha)\le s\le1$ holds both faces, because at $B^*$ both vertices give the barrier face the value $\nu$.

\paragraph{The escape time} Tributaries near the barrier start near $B^*$, where $W_N$ blows up. So $W$ is finite on the whole dart $K\setminus\Hset$ and tends to $+\infty$ at the barrier, logarithmically for $\nu<1$ and like $1/{\rm distance}$ for $\nu=1$. As $\nu\downarrow\sin\alpha$, $c$ and $B^*$ fall into the apex and the dart disappears; at $\nu=1$ the barrier is the horizontal segment $y=\cot\alpha$, the bound of Proposition~\ref{prop:kind}(b).

\begin{figure}[htbp]
\centering\includegraphics[width=\textwidth]{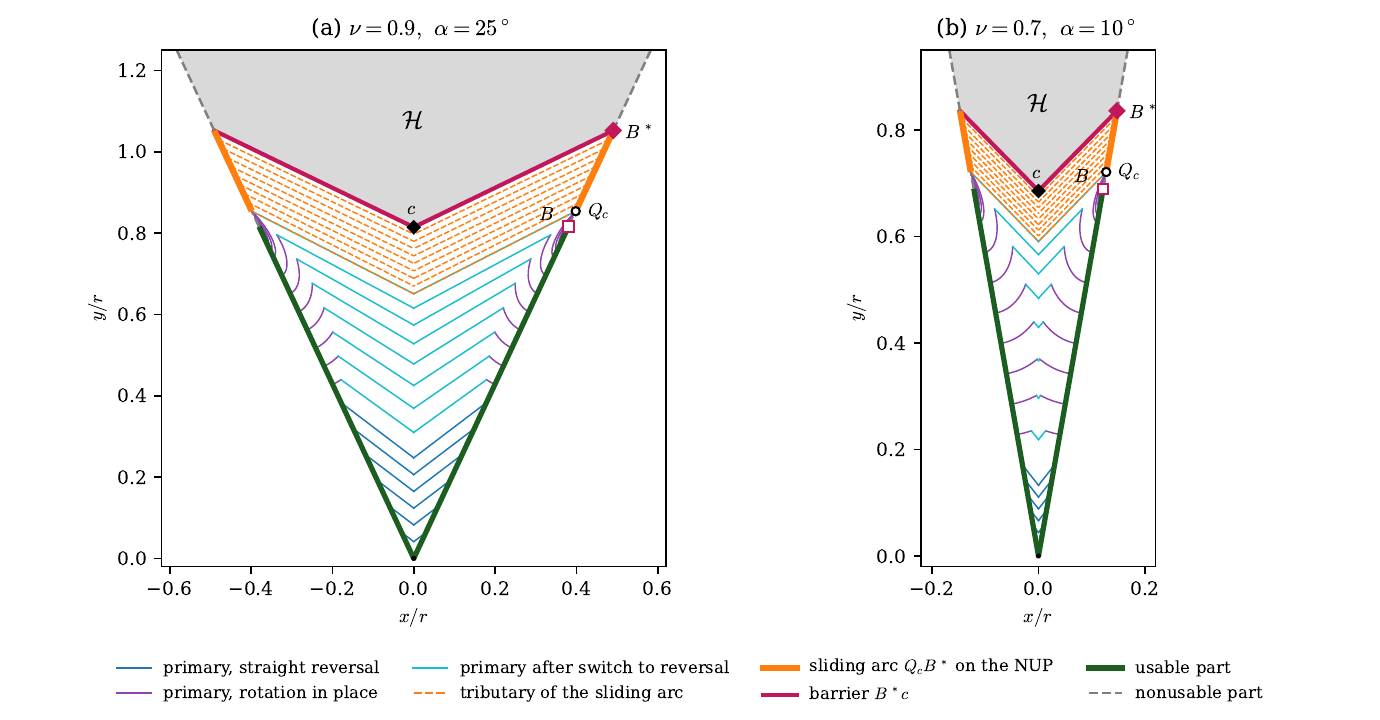}
\caption{Synthesis for (a) $\nu=0.9$, $\alpha=25^\circ$ and (b) $\nu=0.7$, $\alpha=10^\circ$, in units of $r$. Primaries leave the usable part: straight reversal, rotation in place, and reversal after the switch. Dashed lines are tributaries of the sliding arc $Q_cB^*$. The barrier $B^*c$ bounds the holding region $\Hset$ (grey).}\label{fig:synthesis}
\end{figure}

\paragraph{The synthesis} On the right half of the dart, the escape time $W$ is defined by four families of characteristics, each taken up to its first contact with the front axis or, for the rotation arcs that re-exit, with the ray: the reversal primaries $\Pi_T$, the rotation arcs $\Pi_R$, the reversal segments after the switch $\Pi_{RT}$ ($\sin\alpha<\rho_f\le\rho_{f,c}$), and the tributaries $\Pi_S$ ($\rho_c\le\rho<\rho^*$). On the left it is the mirror image, $W=+\infty$ on $\Hset$, and on the front axis the two halves meet. Figure~\ref{fig:synthesis} shows the synthesis for two parameter pairs, and Table~\ref{tab:quantities} lists its key quantities.

\begin{table}[htbp]
\centering\small
\caption{Key quantities, in units of $r$ and $1/\Omega_p$.}\label{tab:quantities}
\begin{fittable}\begin{tabular}{cccccccc}
\toprule
$\nu$ & $\alpha$ & $\rho_B$ & $\rho_c$ & $\tau_c=W(Q_c)$ & $\rho^*$ & $y_c$ & $\kappa$\\
\midrule
0.5 & $20^\circ$ & 0.5 & 0.5024 & 0.1690 & 0.5077 & 0.1763 & 5.147\\
0.7 & $10^\circ$ & 0.7 & 0.7320 & 0.5158 & 0.8486 & 0.6854 & 0.8727\\
0.9 & $25^\circ$ & 0.9 & 0.9419 & 0.5203 & 1.1607 & 0.8144 & 0.4579\\
1 & $30^\circ$ & 1 & 1.0565 & 0.5712 & 2 & 1.7321 & double zero\\
\bottomrule
\end{tabular}\end{fittable}
\end{table}

\section{The value and its threshold}\label{sec:value}

\paragraph{Axis crossings} A rotation arc meets the front axis at retrograde time $\tau_0$ exactly when $\rho_f=\nu\tau_0\cot\theta$, $\theta=\alpha+\tau_0$. The crossing height is $y=\nu\tau_0/\sin\theta$ and $W=\tau_0$ there. The crossing comes before the switch when $\nu\tau_0\cos\theta\ge\sin^2\theta$, that is when
\[
A(\theta)=\theta-\frac{\sin^2\theta}{\nu\cos\theta}\ \ge\ \alpha .
\]
Since $A$ rises to a maximum and then falls, some rotation arc reaches the axis before its switch exactly when $\alpha<\alpha_A(\nu)=\max_\theta A(\theta)$; we call the opposite case condition (A). Under (A) every characteristic reaches the axis in reversal mode, and straight reversal is a saddle for both halves of $W=\min(W_L,W_R)$ there. When (A) fails, the rotation-mode crossings fill an interval of heights, and on it both halves arrive in rotation mode, each turning toward its own side. At such a crossing let $b=\partial_yW_R=\sin\theta/(\nu-\rho_f)$ and
\[
\chi(y)=\frac{\nu\sqrt{1+y^2}}{y}-1 .
\]
The quantity $\chi$ comes from the viscosity test on the axis: on the segment of supergradients of $\min(W_L,W_R)$ there, the smallest value of $H$ is $\min\{0,1-b\,\chi(y)\}$ (Lemma~\ref{lem:axis}). It also has a meaning in play. A pursuer that rotates against the evader's sideways velocity, $\omega=-u_x/y$, and reverses with the rest of its budget keeps the evader on the axis, provided $|u_x|\le y$; then $\dot y=u_y+1-|u_x|/y\ge-\chi(y)$, with equality for the \emph{axial chase} control $\mathbf u=\nu(1,-y)/\sqrt{1+y^2}$. That control needs $\nu\le y\sqrt{1+y^2}$, which fails at some rotation-mode crossings, but it holds wherever (A$'$) below fails. Indeed, with $s=\sin\theta$ and $c=\cos\theta$, (A$'$) fails at a crossing when $\nu\bigl(s\sqrt{1+y^2}-y\bigr)>y(s-yc)$. In rotation mode $yc=\rho_f\ge s$, so $y\ge\tan\theta$ and both sides are at most $0$. If $\nu>y\sqrt{1+y^2}$, the left side is at most $y\sqrt{1+y^2}\bigl(s\sqrt{1+y^2}-y\bigr)$, and the inequality would give $sy+c>\sqrt{1+y^2}$, contrary to the Cauchy--Schwarz inequality. So where (A$'$) fails, an evader can run down the axis at speed $\chi(y)$ against such a pursuer. Condition (A$'$) asks that this never be faster than $W$ allows:
\[
\text{(A$'$)}\qquad b\,\chi(y)\le1\quad\text{at every crossing before the switch.}
\]
Under (A) there is no such crossing, so (A) implies (A$'$).

\paragraph{The threshold} Let $\theta^*\in(0,\pi/2)$ solve $\sin\theta^*=\nu\cos^2\theta^*$, a quadratic equation in $\sin\theta^*$ with root $\sin\theta^*=2\nu/\bigl(1+\sqrt{1+4\nu^2}\bigr)$, and set
\begin{equation}\label{eq:astar}
\alpha^*(\nu)=\theta^*-\sin\theta^*\cos\theta^* .
\end{equation}
$\alpha^*$ increases with $\nu$, and $\alpha^*(1)\approx10.33^\circ$, so (A$'$) holds for every $\nu\le1$ once $\alpha\ge\alpha^*(1)$. (A) holds for every $\nu\le1$ once $\alpha\ge\alpha_A(1)\approx13.75^\circ$. Figure~\ref{fig:kind}(b) shows both curves.

\begin{theorem}[Value]\label{thm:value}
Let $\sin\alpha<\nu\le1$ and $\alpha\ge\alpha^*(\nu)$, and let $W$ be the escape time of Section~\ref{sec:synthesis}, with $W=+\infty$ on $\Hset$. Then $V_E=V_P=W$ on all of $K$. In particular $\Hset=\{V_E=+\infty\}=\{V_P=+\infty\}$, the corner $c$ and $B^*$ included. For every $\x_0\in K\setminus\Hset$ and $\varepsilon>0$ there is $h_0>0$ such that, for $h<h_0$, a sampled evader feedback forces exit before $W(\x_0)+\varepsilon$ against every pursuer control, and a sampled pursuer feedback keeps the state in $K$ up to $W(\x_0)-\varepsilon$ against every evader control. Neither reads the opponent's current control, so the information pattern changes the value nowhere.
\end{theorem}

The proof is in Appendix~\ref{app:value}. The appendix is self-contained; under (A) it has the structure of the verification for the Reeds--Shepp pursuer \citep[Appendix~B]{ruiz2026rs}, with three new devices: a guard that keeps the state off the nonusable ray without reading the evader's control, a constant-heading exit near $B$, where $\nabla W$ blows up, and a holding argument in which the only possible leak, near $B^*$, lands where $W$ is arbitrarily large. When (A) fails but (A$'$) holds, the pursuer uses on the rotation-mode stretch of the axis a \emph{layer feedback}: with $s=\min(1,|x|/\varepsilon)$, it rotates toward the evader at rate $s$ and reverses with the rest. The plain saddle feedback would be a relay at the axis, and an evader sliding along the axis would make the two rotations average out and gain at rate $\nu b-1$ wherever that is positive.

\emph{Sign convention.} We write the Isaacs equation as $F(\x,\nabla W)=0$ with $F=-H$, the form taken by the dynamic programming principle for an exit time \citep{bardi1997}. A continuous $W$ is a viscosity subsolution if $F\le0$, that is $H\ge0$, at every $\p\in D^+W(\x)$, and a supersolution if $H\le0$ at every $\p\in D^-W(\x)$. Where $W$ is differentiable both reduce to $H=0$. All viscosity statements below use this convention.

The threshold is sharp.

\begin{proposition}[Sharpness]\label{prop:sharp}
Let $\sin\alpha<\nu\le1$. Condition (A$'$) holds exactly when $\alpha\ge\alpha^*(\nu)$, and $W=\min(W_L,W_R)$ passes the viscosity subsolution test along the front axis exactly when (A$'$) holds. If $\alpha<\alpha^*(\nu)$, then $W$ is not the value: near every crossing with $b\,\chi(y)>1$, the evader's axial chase makes $W$ fall at a rate above $1$ against every pursuer control.
\end{proposition}

The proof is in Appendix~\ref{app:sharp}. The failing crossings are exactly those strictly between one height $y_e$ (Lemma~\ref{lem:gamma}, part 5) and the top crossing, where the switch curve meets the axis; at both ends of the rotation-mode stretch the switch lies on the axis, $\upsilon=0$ and $b\,\chi(y)=1$. At $(\nu,\alpha)=(0.9,5^\circ)$ they form the band $0.764\le y\le0.86$. Closed-loop play there shows the size of the gap: against the layer pursuer, an evader that starts on the band, plays the axial chase and then follows the synthesis exits up to $0.008$ earlier than $W$.

\section{The corrected synthesis below the threshold}\label{sec:corrected}

Throughout this section $\sin\alpha<\nu\le1$ and $\alpha<\alpha^*(\nu)$. We write $\Wold$ for the escape time of Section~\ref{sec:synthesis} and $U$ for its right half, continued past the front axis along the rotation arcs. Let $y_e$ be the lowest crossing where (A$'$) fails, so that $b\,\chi(y_e)=1$, and $J=(0,y_e)$. Let $\Omega$ be the part of $\{x>0\}$ covered by rotation arcs before they switch, and at $\x\in\Omega$ write $\theta$ and $\rho_f$ for the costate angle and the label of the rotation arc through $\x$, so that $\nabla U=\Lambda\e(\theta)$ with $\Lambda=1/(\nu-\rho_f)$, and $\delta=\vartheta-\theta$, $d=\|\x-(1,0)\|$.

\paragraph{The curve $\Gamma$} Let $\Delta\p=\psw-\nabla U$, with $\psw$ from \eqref{eq:psw}. The curve $\Gamma$ is the integral curve through $J$ of
\begin{equation}\label{eq:gamma}
\frac{d\x}{d\xi}=\frac{(-\Delta p_y,\ \Delta p_x)}{\|\Delta\p\|},
\end{equation}
oriented so that it leaves $J$ upward. On the axis $\psw$ has slope $\sin\vartheta/(\nu-\sin\vartheta)=1/\chi(y)$ along the axis, so $\Delta\p$ is horizontal exactly where $b\,\chi=1$: $\Gamma$ leaves the axis tangentially at $J$. Equation~\eqref{eq:gamma} says that $\psw\cdot\Gamma'=\nabla U\cdot\Gamma'$, which is the condition for an escape time that equals $U$ on $\Gamma$ to have the costate $\psw$ on the reversal lines that leave $\Gamma$.

\begin{figure}[htbp]
\centering\includegraphics[width=\textwidth]{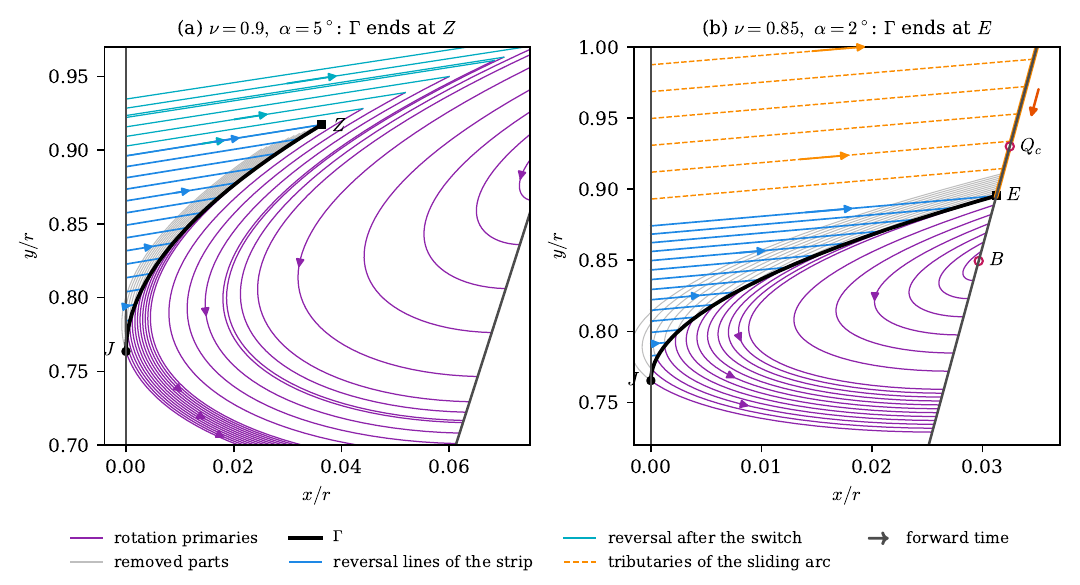}
\caption{The corrected synthesis near $J$, with the horizontal scale enlarged. (a) $\nu=0.9$, $\alpha=5^\circ$: $\Gamma$ ends at $Z$ on the old switch curve. (b) $\nu=0.85$, $\alpha=2^\circ$: $\Gamma$ ends at $E$ on the ray, and the sliding arc starts at $E$ instead of $Q_c$. Rotation primaries are cut at $\Gamma$; their removed parts are grey. Arrowheads show forward time: the state runs along the reversal lines toward $\Gamma$ or the ray, along the rotation arcs toward the usable part, and down the ray toward $E$.}\label{fig:corner}
\end{figure}

\paragraph{Escape times in this section} $\Wold$ is the escape time of Section~\ref{sec:synthesis}; $U$ is its right half, continued past the front axis along the rotation arcs; $V$ is the escape time carried by the reversal lines from the generating curve $G$, defined in Proposition~\ref{prop:corrected}; and $\widetilde W$, the corrected escape time, is $V$ on those lines and $U$ on the rest of the right half of the dart, with its mirror image on the left. On the ray, $W(\rho)$ denotes the value that Proposition~\ref{prop:corrected} gives the generating curve there.

\begin{proposition}[Corrected synthesis]\label{prop:corrected}
Let $\Gamma$ run from $J$ until it meets the old switch curve at a point $Z$ (case~S) or the ray at a point $E$ (case~E). Let $G$ be the \emph{generating curve}: $\Gamma$ followed, in case~S, by the old switch curve from $Z$ to $Q_c$ and the sliding arc from $Q_c$ to $B^*$, and in case~E by the ray from $E$ to $B^*$. Give $G$ the values $U$ on $\Gamma$ and on the switch curve, and on the ray $W(\rho)=U(\rho_0)+\int_{\rho_0}^\rho(-1/f)$, with $\rho_0=\rho_c$ in case~S and $\rho_0=\rho_E$ in case~E. From each point of $G$ a reversal line runs backward along $(-\nu\cos\vartheta,\nu\sin\vartheta-1)$, with $\vartheta$ taken at the source, up to the front axis; on it set $V=W({\rm source})+s$. The corrected escape time $\widetilde W$ is $V$ on the union $\Tfam$ of these lines, $U$ on the rest of the right half of the dart, its mirror image on the left, and $+\infty$ on $\Hset$. Then:
\begin{enumerate}
\item $\widetilde W$ is finite and continuous on the dart, $+\infty$ on $\Hset$, and solves $H=0$ classically on the dart off $\Gamma$, its mirror image, the front axis, $B$ and its mirror image. At the usable part and the nonusable ray its derivatives are one-sided, those of the characteristic charts extended to the boundary.
\item Along $\Gamma$, $\widetilde W$ has a concave kink, $\widetilde W=\min(U,V)$ locally, and $H\ge0$ on the segment between $\psw$ and $\nabla U$: the viscosity subsolution test holds.
\item Every reversal line reaches the axis in reversal mode, so the axis test holds above $J$; below $J$ the crossings pass (A$'$).
\item The reversal lines from $\Gamma$ land on the axis in increasing order, and with the old reversal segments beyond $Z$, or the tributaries beyond $E$, they tile $\Tfam$.
\item Every rotation arc that reaches $\Gamma$ is cut there and never returns to the rotation side.
\end{enumerate}
\end{proposition}

The reversal lines carry the constant costate $\psw$ of their source, with $H(\psw)=0$ and $\psw\cdot(-\nu\cos\vartheta,\nu\sin\vartheta-1)=1$; followed backward, $\sigma$ grows from $0$, so they stay in reversal mode. On the old switch curve $\nabla U=\psw$, and on the ray $\psw$ is the sliding costate, so the whole family is one family of characteristics with a single rule: the evader aims at the pursuer's near wheel. In case~S only the strip between the axis and $\Gamma$ is new; in case~E the sliding arc starts at $E$ instead of $Q_c$, and above $Q_c$ the escape time is the old one lowered by a constant. If $\Gamma$ ends exactly at $Q_c$ the two descriptions coincide. Table~\ref{tab:landmarks} gives the landmarks of the construction for five parameter pairs. Items 1--5 rest on the following properties of $\Gamma$.

\begin{table}[htbp]
\centering\small
\caption{Landmarks of the corrected synthesis, in units of $r$ and $1/\Omega_p$: the start $J=(0,y_e)$ of $\Gamma$ and the escape time there, the end point of $\Gamma$ ($Z$ on the old switch curve in case~S, $E$ on the ray in case~E), the arclength of $\Gamma$, and the angle $\gamma_Z$ at which $\Gamma$ crosses the switch curve or the distance $\rho_E$ of $E$ from the apex.}\label{tab:landmarks}
\begin{fittable}\begin{tabular}{@{}cccccccc@{}}
\toprule
$\nu$ & $\alpha$ & $\alpha^*(\nu)$ & case & $y_e$ & $\widetilde W(J)$ & end point & length of $\Gamma$; $\gamma_Z$ or $\rho_E$\\
\midrule
0.9 & $5^\circ$ & $8.78^\circ$ & S & 0.7635 & 0.3888 & $Z=(0.0363,\,0.9173)$ & $0.1592$; $\gamma_Z=10.2^\circ$\\
0.95 & $7^\circ$ & $9.56^\circ$ & S & 0.7804 & 0.4330 & $Z=(0.0151,\,0.8831)$ & $0.1042$; $\gamma_Z=14.0^\circ$\\
1 & $8^\circ$ & $10.33^\circ$ & S & 0.8073 & 0.4466 & $Z=(0.0129,\,0.9056)$ & $0.0994$; $\gamma_Z=14.7^\circ$\\
0.9 & $3^\circ$ & $8.78^\circ$ & E & 0.7903 & 0.3170 & $E=(0.0507,\,0.9673)$ & $0.1860$; $\rho_E=0.9686$\\
0.85 & $2^\circ$ & $8.01^\circ$ & E & 0.7653 & 0.2721 & $E=(0.0313,\,0.8953)$ & $0.1347$; $\rho_E=0.8959$\\
\bottomrule
\end{tabular}\end{fittable}
\end{table}

\begin{lemma}[The curve $\Gamma$]\label{lem:gamma}
With the notation above, and orienting $\Gamma$ by \eqref{eq:gamma}:
\begin{enumerate}
\item Followed backward, every rotation arc that meets $\Gamma$ crosses it from the rotation side into the strip and does not come back.
\item The reversal lines cross $\Gamma$ into the strip and do not focus before the axis.
\item The landing height $\bar y$ of the reversal line from $\Gamma(\xi)$ increases strictly with $\xi$.
\item $H\ge0$ on the segment between $\psw$ and $\nabla U$ at every point of $\Gamma$.
\item The failing crossings are exactly those strictly between $y_e$ and the top crossing.
\item $\Gamma$ stays in $\Omega$ until it meets the old switch curve above the crossings, or the ray at a point $E$ with $\nu<\rho_E\le\rho_c$. Along $\Gamma$, $U$ increases strictly, so $\Gamma$ stays away from $B$, the apex and the usable part.
\item Near $J$, $\Gamma$ is the graph $x=\tfrac12\kappa_J(y-y_e)^2+o((y-y_e)^2)$ with $\kappa_J>0$.
\end{enumerate}
\end{lemma}

Parts 2 and 3 rest on one inequality, valid at every point of $\Omega$:
\begin{equation}\label{eq:star}
\nu\tan\tfrac{\delta}{2}\;<\;d-x\cos\vartheta=\frac{(1-x)(1-2x)+y^2}{d},
\end{equation}
which holds because $\delta<\vartheta$, $\nu\le1$, $x\le y\tan\alpha$ and $\tan\alpha<1/3$. The proof of the lemma is in Appendix~\ref{app:gamma}.

\begin{theorem}[Value below the threshold]\label{thm:corrected}
Let $\sin\alpha<\nu\le1$ and $\alpha<\alpha^*(\nu)$, and let $\widetilde W$ be the corrected escape time of Proposition~\ref{prop:corrected}. Then $V_E=V_P=\widetilde W$ on all of $K$, and sampled feedbacks that read only past states are $\varepsilon$-optimal for both players.
\end{theorem}

The proof is in Appendix~\ref{app:corrected}. Its two delicate points are the pursuer's strategy near $J$, where the layer feedback of Theorem~\ref{thm:value} meets a band of rotation along $\Gamma$, and the evader's treatment of $J$. Continued below $J$, $\Gamma$ also lies in $x>0$ and runs down to the usable part, and its reversal lines give a classical solution of $H=0$ that lies below $U$ (by up to $0.015$ at $(0.9,5^\circ)$). That function is not part of $\widetilde W$: its family ends on the reversal line from a point of the usable part, across which it would jump up to $U$, so an evader that followed it could be pushed across that line. The level-set solver confirms that the value there is $U$.

\begin{remark}[The type of $\Gamma$]\label{rem:equivocal}
At a point of $\Gamma$, let $\mathbf u_V=-\nu\psw/\|\psw\|$ and $\mathbf u_U=-\nu\nabla U/\|\nabla U\|$ be the evader's controls on the two sides (on the reversal lines the evader aims at the near wheel $(1,0)$), and write $f(\mathbf u,a)=\mathbf u+w_a(\x)$. Since $\sigma(\x,\psw)=0$ on $\Gamma$, every pursuer control $a$ on the edge of the diamond between $T$ and $R$ gives $\psw\cdot f(\mathbf u_V,a)=-1$. Using $H(\x,\nabla U)=H(\x,\psw)=0$ and the identity $\rho_f-\sin\theta=d\sin\delta$ of Appendix~\ref{app:gamma},
\[
\begin{gathered}
\Delta\p\cdot f(\mathbf u_V,T)=\Lambda\sin\delta\,\bigl(d-\nu\tan\tfrac{\delta}{2}\bigr)>0,\\
\Delta\p\cdot f(\mathbf u_V,R)=-\nu\Lambda(1-\cos\delta)<0,\quad
\Delta\p\cdot f(\mathbf u_U,R)=\nu\Lambda_s(1-\cos\delta)>0,
\end{gathered}
\]
the first by \eqref{eq:star}, with $\Lambda_s=1/(\nu-\sin\vartheta)$. The vector $\Delta\p$ is normal to $\Gamma$ and points into the rotation side. So the reversal lines reach $\Gamma$ transversally, the rotation arcs leave it on the other side, and the mix of $T$ and $R$ with $\Delta\p\cdot f=0$ moves the state along $\Gamma$ with $\psw\cdot f=\nabla U\cdot f=-1$, toward $J$, because $U$ increases along $\Gamma$ (Lemma~\ref{lem:gamma}). At each point of $\Gamma$ an optimal path that arrives along a reversal line may therefore cross onto a rotation arc or run along $\Gamma$ at the same cost. The evader makes that choice, and the pursuer's mix, which keeps the state on $\Gamma$, depends on the evader's control. In Isaacs' terms $\Gamma$ is an equivocal surface \citep{isaacs1965,lewin1994}; in the naming of \citet{ruiz2023} it is a pursuer's equivocal surface. There the same structure, with tributaries along which the pursuer reverses and the evader aims at the near wheel, appears for $\nu>1$ and a pursuer with a body, and the surface is integrated numerically; \eqref{eq:gamma} is its defining equation, with a right-hand side that is explicit up to the label of the rotation arc through the point. Defining an equivocal surface by an ordinary differential equation goes back to \citet[Eq.~(28)]{lewin1979}. On the points of the 17 parameter pairs of Appendix~\ref{app:corrnum} the mix puts weight between $0.83$ and $1$ on rotation, tending to $1$ at $Z$, where $\Delta\p\to0$. The proof of Theorem~\ref{thm:corrected} does not use the path along $\Gamma$, so the pursuer's mix, which depends on the evader's current control, never has to be played. That mix is a nonanticipative strategy for $V_P$, but it is not a state feedback, and in the information pattern of \citet{lewin1979}, where a player sees only the state, it is not available.
\end{remark}

\begin{figure}[htbp]
\centering\includegraphics[width=\textwidth]{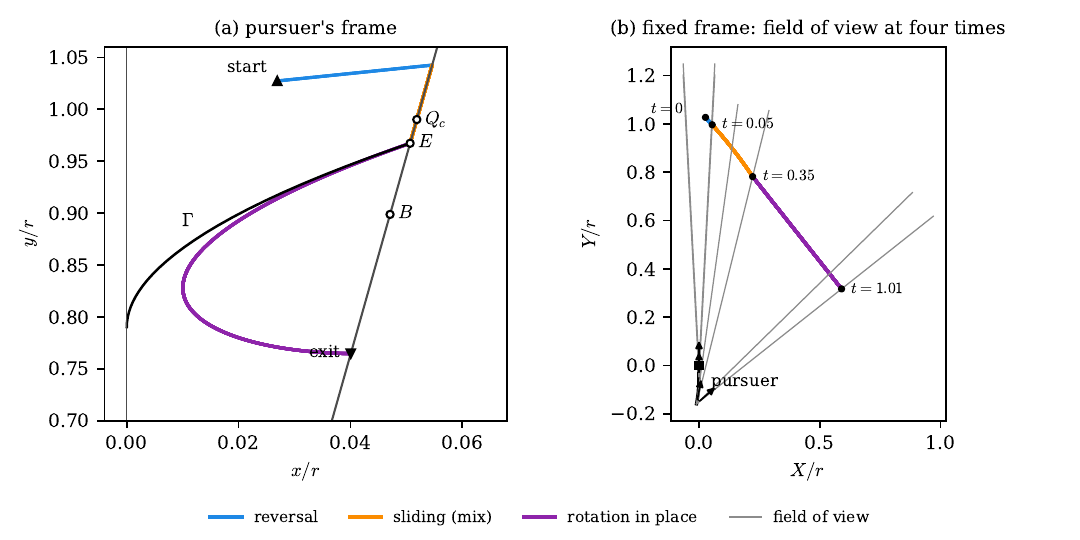}
\caption{One play of the corrected synthesis at $\nu=0.9$, $\alpha=3^\circ$ (case E), from a point on the ray tributaries, with the corrected evader and the synthesis pursuer. (a) In the pursuer's frame: reversal toward the ray, sliding down to $E$ while the pursuer mixes reversal and rotation, then the rotation arc from $E$ to the usable part. The exit time, $1.0074$, matches $\widetilde W=1.0075$. (b) The same play in a fixed frame, the pursuer starting at the origin and heading up. It backs off, mixes while the evader slides, and then turns in place by $38^\circ$ toward the evader. Grey rays show its field of view at the start, at the start of the slide, at $E$ and at the exit.}\label{fig:world}
\end{figure}

Figure~\ref{fig:world} follows one play of the corrected synthesis in case E, in the pursuer's frame and in a fixed frame.

Figure~\ref{fig:corner} shows both cases; its arrows give the direction of forward time. At $(0.9,5^\circ)$, $\Gamma$ runs from $J=(0,0.7635)$ to $Z=(0.0363,0.9173)$, and the correction reaches $0.0045$. At $(0.85,2^\circ)$, $\Gamma$ reaches the ray at $\rho_E=0.896$, below $Q_c$ at $\rho_c=0.931$, and the sliding arc starting at $E$ lowers the escape time above $Q_c$ by $0.032$. In the $(\nu,\alpha)$ plane, $\Gamma$ reaches the ray first for $\nu$ above about $0.40$ at $\alpha=0.5^\circ$, $0.67$ at $2^\circ$ and $0.90$ at $4^\circ$, and never from $\alpha=5^\circ$ on (Figure~\ref{fig:kind}(b)).

\section{Numerical comparison}\label{sec:numerics}

We compare both syntheses with numerical solutions of the reach-time equation
\[
\partial_t\zeta=\min\{0,\widetilde H(\x,\nabla\zeta)\},\qquad \widetilde H(\x,\p)=-\nu\|\p\|+\max(|p_y|,|p_xy-p_yx|),
\]
initialized by the signed distance to the boundary of the cone, positive inside \citep{mitchell2005}; the computed escape time is the first $t$ with $\zeta<0$. We use two schemes (Appendix~\ref{app:solvers}). The first, with fifth-order WENO differences \citep{jiang2000} and third-order TVD Runge--Kutta steps \citep{shu1988}, is accurate where the escape time is smooth, but it is not monotone, so its agreement with the syntheses is observed, not guaranteed. The second is a first-order monotone version. The level-set equation satisfies the structure conditions under which its Cauchy problem has a comparison principle, so on the whole plane this scheme converges locally uniformly to the viscosity solution \citep{barles1991}. Our runs use bounded boxes, whose edge treatment this result does not cover; enlarging the boxes changes the escape times near the comparison points by at most $10^{-4}$ at $h=5\times10^{-4}$ (Appendix~\ref{app:solvers}). We use this scheme below the threshold, where the classical and corrected syntheses differ by $10^{-3}$ to $3\times10^{-2}$. These computations are evidence, not proof.

\paragraph{Classical synthesis} On the whole cone the high-order solver uses no characteristic information. Table~\ref{tab:solver} compares it with $W$ on fixed lattices: no escape node and no holding node is misclassified, and at $(0.9,25^\circ)$ the largest error on the primaries falls from $3.5\times10^{-3}$ to $9.9\times10^{-4}$ and to $2.0\times10^{-4}$ as $h$ halves twice. On the tributaries the solver converges at about first order, because it smears the sliding boundary, so the sliding arc was also checked in closed-loop play: no pursuer or evader attack we tried beats $W$ beyond the time-step error, and the pursuer's best response on the nonusable ray is the minimal mix (Appendix~\ref{app:classical}). At $(0.9,10^\circ)$, where (A) fails and (A$'$) holds, the solver matches $W$ near the rotation-mode stretch of the axis to $1.2\times10^{-5}$. Against a relay pursuer an evader that slides down the axis exits $0.021$ earlier than $W$; against the layer feedback the earliest exit is $4.6\times10^{-3}$ earlier than $W$ at $\varepsilon=0.02$ and $9\times10^{-4}$ earlier at $\varepsilon=0.005$.

\begin{table}[htbp]
\centering\small
\caption{Classical synthesis against whole-cone level-set runs on fixed lattices (spacing $0.02$ for $(0.9,25^\circ)$, shared by its three runs, and $0.01$ otherwise). No escape node and no holding node is misclassified. Holding: nodes beyond the barrier that the solver has not left by the horizon, consistent with holding but not certified. Censored: nodes with finite $W$ above $0.98$ of the horizon.}\label{tab:solver}
\begin{fittable}\begin{tabular}{@{}cccccccc@{}}
\toprule
$(\nu,\alpha)$ & $h$ & horizon & escape & primaries: & tributaries: & holding & censored\\
 & & & nodes & largest (median) & median & nodes & \\
\midrule
$(0.9,25^\circ)$ & 0.01 & 6 & 427 & $3.5\times10^{-3}$ ($1.4\times10^{-5}$) & 0.17 & 538 & 2\\
 & 0.005 & 6 & 427 & $9.9\times10^{-4}$ ($2.7\times10^{-6}$) & 0.10 & 538 & 2\\
 & 0.0025 & 6 & 427 & $2.0\times10^{-4}$ ($2.2\times10^{-7}$) & 0.057 & 538 & 2\\
$(0.7,10^\circ)$ & 0.0025 & 8 & 301 & $2.2\times10^{-4}$ ($7.4\times10^{-9}$) & 0.046 & 223 & 0\\
$(0.5,20^\circ)$ & 0.0025 & 8 & 52 & $5.8\times10^{-6}$ ($1.8\times10^{-6}$) & --- & 398 & 0\\
$(1,30^\circ)$ & 0.01 & 25 & 5448 & $3.3\times10^{-3}$ ($1.3\times10^{-5}$) & 0.45 & 1640 & 2651\\
\bottomrule
\end{tabular}\end{fittable}
\end{table}

\begin{figure}[htbp]
\centering\includegraphics[width=\textwidth]{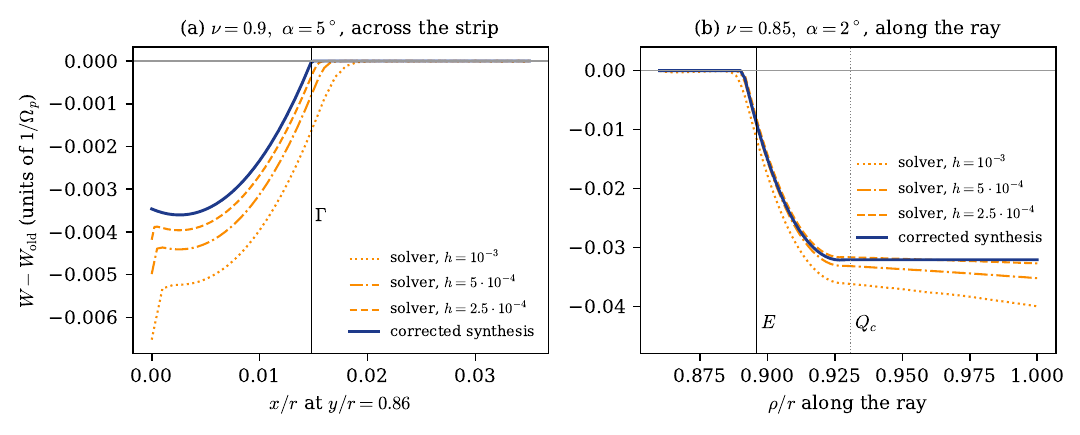}
\caption{The corrected synthesis against the level-set solver, as differences from the old synthesis. (a) $\nu=0.9$, $\alpha=5^\circ$, along $y=0.86$ across the strip: the solver approaches the corrected escape time from below as $h$ halves. (b) $\nu=0.85$, $\alpha=2^\circ$, along the ray at the fixed distance $0.002$ inside it, three grids: the sliding arc starts at $E$, and above $Q_c$ the escape time is the old one lowered by $0.032$.}\label{fig:check}
\end{figure}

\paragraph{Corrected synthesis} Below the threshold the monotone scheme was run on the whole right half of the dart, with no boundary data from either synthesis, and on smaller boxes whose top and bottom rows carry the old synthesis (Appendix~\ref{app:corrnum}). Table~\ref{tab:mono} compares it with $\widetilde W$ at fixed points in the strip and on the tributaries above $E$. It approaches $\widetilde W$ from below at nearly first order. Extrapolated with the observed ratio, its limit lies $0.8\times10^{-3}$ to $2.0\times10^{-3}$ below $\widetilde W$ on the boxes and within $2.8\times10^{-3}$ of it on the whole dart, and the two runs agree at these points to within $9\times10^{-4}$ at $h=2.5\times10^{-4}$. Extrapolating from other triples of grids moves the limits by up to $2.7\times10^{-3}$. That is a sensitivity check, not an error bound: the finite-grid errors are larger, and the comparison is empirical support rather than a certified accuracy. In case E the old synthesis lies $4.1\times10^{-3}$ to $3.2\times10^{-2}$ above $\widetilde W$ at the same points; except at the lowest strip point at $(0.9,3^\circ)$, where the margin is small, that is more than twice the sensitivity. In case S the two syntheses differ by less, and the high-order solver separates them (Figure~\ref{fig:check}(a)): its gap to $\widetilde W$ halves with $h$, to $4.6\times10^{-4}$ in the strip at $(0.9,5^\circ)$, while its gap to the old synthesis stays near $5\times10^{-3}$. In case E that solver ends above $\widetilde W$ near $J$, by up to $2.8\times10^{-3}$, so near $J$ the two schemes lie on opposite sides of $\widetilde W$, an observed bracket rather than a proved one; and closed-loop play with the exact feedbacks finds no pursuer that holds the corrected evader beyond $\widetilde W$ (Appendix~\ref{app:corrnum}).

\begin{table}[htbp]\centering\small
\caption{Monotone first-order solver against the corrected synthesis at fixed points: $x=x_\Gamma(y)/2$ in the strip, and half the cone's width on the tributaries above $E$. Gap: solver $-\ \widetilde W$ on the boxes at $h=1.25\times10^{-4}$. Limits: Richardson extrapolation with the observed ratio, from $h=5\times10^{-4}$, $2.5\times10^{-4}$, $1.25\times10^{-4}$ on the boxes and from $h=10^{-3}$, $5\times10^{-4}$, $2.5\times10^{-4}$ on the whole dart, which uses no data from either synthesis. All entries in units of $10^{-3}$.}\label{tab:mono}
\begin{fittable}\begin{tabular}{@{}llcccc@{}}\toprule
$(\nu,\alpha)$ & point & gap & limit, boxes & limit, whole dart & $\Wold-\widetilde W$\\\midrule
$(0.9,5^\circ)$, case S & strip, $y_e+0.04$ & $-4.9$ & $-0.9$ & $-2.0$ & $+1.4$\\
 & strip, $y_e+0.07$ & $-5.1$ & $-0.8$ & $-2.0$ & $+3.0$\\
 & strip, $y_e+0.10$ & $-4.9$ & $-0.9$ & $-1.9$ & $+2.9$\\
$(0.9,3^\circ)$, case E & strip, $y_e+0.04$ & $-10.4$ & $-0.9$ & $-2.0$ & $+4.1$\\
 & strip, $y_e+0.07$ & $-11.2$ & $-1.2$ & $-2.8$ & $+11.0$\\
 & tributaries, $y_E+0.03$ & $-15.7$ & $-1.8$ & $-2.6$ & $+10.1$\\
 & tributaries, $y_E+0.06$ & $-16.9$ & $-2.0$ & $-2.5$ & $+10.1$\\
$(0.85,2^\circ)$, case E & strip, $y_e+0.04$ & $-17.0$ & $-1.0$ & $+1.7$ & $+7.9$\\
 & strip, $y_e+0.07$ & $-18.4$ & $-2.0$ & $-1.6$ & $+21.0$\\
 & tributaries, $y_E+0.03$ & $-24.3$ & $-1.9$ & $-2.1$ & $+32.1$\\
 & tributaries, $y_E+0.06$ & $-26.4$ & $-2.0$ & $-2.3$ & $+32.1$\\\bottomrule
\end{tabular}\end{fittable}\end{table}

\section{Comparison of three pursuers}\label{sec:comparison}

Table~\ref{tab:compare} compares the conic escape game for the forward-only Dubins pursuer of \citet{lewin1979}, the Reeds--Shepp pursuer of \citet{ruiz2026rs} and the differential-drive pursuer. The Reeds--Shepp car and the differential-drive robot share the reversal-based classification thresholds; the forward-only Dubins car cannot use the straight-reversal argument, and its classification differs. The geometry differs as well. Reversal shortens the usable part of the Dubins game by $2r\sin\alpha$; the DDR's usable part is longer than the Reeds--Shepp one by $r\sin\alpha$, because the DDR cannot reverse and turn at full rate together, so its best push against the evader on the ray is the larger of the two effects rather than their sum. On the nonusable ray the DDR's radial and angular objectives conflict, which produces the sliding arc; for the Reeds--Shepp car the reverse-turn serves both. The DDR's barrier is straight and its escape time is unbounded on the dart, whereas the Reeds--Shepp barrier is curved and the escape time jumps to $+\infty$ across it. Finally, at the corner of the holding region the Reeds--Shepp pursuer needs two different controls for the two faces, which opens an information-pattern gap; the DDR holds both faces with one control.

\begin{table}[htbp]
\centering\small
\caption{Conic escape game for $0<\alpha<\pi/2$: Dubins pursuer (DC) of \citet{lewin1979}, Reeds--Shepp pursuer (RS) of \citet{ruiz2026rs}, and differential-drive pursuer (DDR, this paper). Entries list features that occur for some parameter values.}\label{tab:compare}
\begin{fittable}\begin{tabular}{>{\raggedright}p{2.6cm}>{\raggedright}p{2.9cm}>{\raggedright}p{3.6cm}>{\raggedright\arraybackslash}p{4.4cm}}
\toprule
 & DC & RS & DDR\\
\midrule
Velocity set & forward at full speed & bow tie & diamond\\
Usable part & $\rho<r(\nu+\sin\alpha)$ & $\rho<r(\nu-\sin\alpha)$, if $\nu>\sin\alpha$ & $\rho<r\nu$, if $\nu>\sin\alpha$\\
Apex usable & all $\nu$ & $\nu>\sin\alpha$ & $\nu>\sin\alpha$\\
Terminal pursuer control & --- & reverse while turning & reversal for $\rho<r\sin\alpha$, rotation in place beyond\\
Sliding arc on the nonusable part & yes & no & yes, $Q_cB^*$, pursuer on a diamond edge\\
Holding region & none reported & $K$ if $\nu\le\sin\alpha$; all but a dart if $\sin\alpha<\nu\le1$; none if $\nu>1$ & same as RS\\
Barrier & absent & curved arcs from $B_\pm$, corner at $(0,y_I)$ & straight segments from $B^*_\pm$ at angle $\arccos\nu$, corner at $(0,r\cot(\alpha+\arccos\nu))$\\
Escape time on the dart & --- & at most $\tau_I$, jumps to $+\infty$ at the barrier & unbounded at the barrier: logarithmic for $\nu<1$, like $1/{\rm distance}$ for $\nu=1$\\
Pursuer on the front axis & dispersal line & relay with Filippov sliding \citep{filippov1988} & reversal; layer feedback for $\alpha^*\le\alpha<\alpha_A$; corrected synthesis for $\alpha<\alpha^*$\\
Value at the corner $c$ & --- & $V_E(c)=\tau_I<V_P(c)=+\infty$ & $V_E=V_P=+\infty$\\
\bottomrule
\end{tabular}\end{fittable}
\end{table}

\section{Conclusion}\label{sec:conclusion}

For a differential-drive pursuer with a forward conic field of view, the escape/holding classification is the same as for the Reeds--Shepp car, but the solution inside the escape region is different: a longer usable part, a sliding arc on the nonusable ray with the pursuer on an edge of its diamond and the evader aiming at the pursuer's near wheel, a straight barrier, and an escape time that grows without bound at the barrier. This escape time is the value of the game in nonanticipative strategies, for either information pattern, exactly when $\alpha\ge\alpha^*(\nu)$. Below that threshold the classical synthesis fails on part of the front axis, and the value is given by a corrected synthesis whose new curve $\Gamma$, an equivocal surface, is the integral curve of an explicit field; the properties needed for the verification follow from closed-form identities and one inequality. A high-order level-set solver agrees with the classical synthesis. Below the threshold, Richardson-extrapolated estimates from a monotone scheme lie within about $3\times10^{-3}$ of the corrected escape time at the tested points, while the old synthesis lies up to $3.2\times10^{-2}$ higher where $\Gamma$ reaches the ray; where $\Gamma$ reaches the switch curve the high-order solver separates the two syntheses. These comparisons are empirical support, not certified error bounds. Closed-loop play with the exact feedbacks finds no pursuer that holds the evader longer than the corrected synthesis allows.

Three questions remain open. For $\nu>1$ and a point pursuer escape is possible from every state, but the minimum escape time has a richer structure, which we have not worked out; interior singular arcs of regular characteristics, absent for $\nu\le1$, appear along the lines $|x|=1$ (Section~\ref{sec:characteristics}). For a pursuer with a body, \citet{ruiz2023} constructs that synthesis from necessary conditions; its singular surfaces include an equivocal surface of the same kind as $\Gamma$ and a state-constraint surface on the cone boundary that plays the role of our sliding arc, and whether it gives the value is the second open question, for which the verification arguments of Appendices~\ref{app:value} and~\ref{app:corrected} are a natural route. The third is the camera's position: with the camera a distance $a$ ahead of the axle, the usable part of each ray shortens to $\rho<\nu-a\cos\alpha$, and for $\sin\alpha<\nu<1$ a large enough offset can make the two information patterns give different answers at the apex (Section~\ref{sec:formulation}).

\section*{Statements and Declarations}
\paragraph{Competing interests} The author declares no competing interests.
\paragraph{Funding} This research did not receive any specific grant from funding agencies in the public, commercial, or not-for-profit sectors.
\paragraph{Data availability} The solvers, run settings and scripts that reproduce every computation, table and figure are available from the author upon reasonable request.
\paragraph{Use of generative AI} During the preparation of this work the author used Claude (Anthropic) in order to edit the text, check derivations and numerical consistency, draft parts of the proofs, and write and run code for the numerical computations and figures. After using this tool, the author reviewed and edited the content as needed and takes full responsibility for the content of the published article.

\appendix
\section{Proof of Theorem~\ref{thm:value}}\label{app:value}

We first prove the theorem under condition (A) and then describe the changes when only (A$'$) holds. Write $\mathcal D=K\setminus\Hset$ for the dart, $\mathcal D_R=\mathcal D\cap\{x>0\}$, $W_R$ for the right half of the synthesis, $W_L(x,y)=W_R(-x,y)$, and $W=\min(W_L,W_R)$ on $\mathcal D$, $W=+\infty$ on $\Hset$. We write $\rho_f$ for the label of a primary and $\rho$ for the label of a tributary, $\tau_s(\rho_f)=\arcsin\rho_f-\alpha$ and $\tau_e(\rho_f)$ for the switch and re-exit times.

\subsection{The synthesis as a function}

\begin{lemma}\label{lem:W}
Assume (A).
\begin{enumerate}[label=(\alph*)]
\item \emph{Charts.} $\mathcal D_R$ is the disjoint union of the images of four characteristic maps, each taken up to its first contact with the front axis or, for the rotation arcs that re-exit, with the ray: $\Pi_T(\rho_f,\tau)$ for $0<\rho_f\le\sin\alpha$; $\Pi_R(\rho_f,\tau)$ for $\sin\alpha<\rho_f<\nu$ and $0<\tau\le\min(\tau_s,\tau_e)$; $\Pi_{RT}(\rho_f,s)$ for $\sin\alpha<\rho_f\le\rho_{f,c}$; and the tributaries $\Pi_S(\rho,s)=\rho\e_r+s\,d_S(\rho)$, $d_S=(-\nu\sin\delta_S,\nu\cos\delta_S-1)$, for $\rho_c\le\rho<\rho^*$. All four Jacobians are positive: $\nu-\sin\alpha$ for $\Pi_T$, $\nu-\rho_f$ for $\Pi_R$, and
\[
\begin{aligned}J_{RT}&=(\nu-\rho_f)\Bigl(1+\frac{y_s}{q\rho_f}\Bigr)+s\,\frac{\nu(\nu-\rho_f)}{q},\\ J_S&=(\nu\sin\gamma-\sin\alpha)+s\,\nu\,\delta_S'(\rho)(\cos\delta_S-\nu),\qquad \gamma=\alpha+\delta_S .\end{aligned}
\]
\item \emph{Gradient.} $W_R$ equals $\tau$ on $\Pi_T$ and $\Pi_R$, $\tau_s(\rho_f)+s$ on $\Pi_{RT}$ and $W_N(\rho)+s$ on $\Pi_S$. It is $C^1$ on $\{\x\in\bar{\mathcal D}_R:W_R(\x)<\infty\}\setminus\{B\}$, the closed half-dart without the barrier and $B$, including the usable part and the ray between $B$ and $B^*$ (there in the sense of one-sided derivatives, which are those of the characteristic charts extended to the boundary), and its gradient is the costate carried by the characteristic: constant on segments and $\e(\theta)/(\nu-\rho_f)$ on rotation arcs. Hence $H(\x,\nabla W_R)=0$ there, with $\sigma<0$ inside rotation arcs, $\sigma>0$ inside segments, and $\sigma=0$ on the switch curve and on the sliding arc $Q_cB^*$. $\nabla W_R$ is continuous and piecewise $C^1$, so it is Lipschitz on compact subsets of that set.
\item \emph{Axis.} For every $M$ there is $\eta>0$ such that $W_R$ extends to the strip $S_\eta=\{-\eta\le x\le0,\ W_R\le M\}$ as a $C^1$ solution of $H=0$ with $\sigma\ge0$, and $W_L<W_R$ on $S_\eta\cap\{x<0\}$. Equality $\sigma=0$ occurs only when $\alpha=\alpha_A$, at the single axis point $(0,\tan\theta_m)$ where the arc with $\theta=\theta_m$, the maximizer of $A$, switches.
\item \emph{Boundary.} $W=0$ on the usable part and at the apex; $W(\x)\to0$ as $\x\to B$ in $\mathcal D$; and $W(\x)\to+\infty$ as $\x$ approaches any point of the barrier from $\mathcal D$, $c$ and $B^*$ included. For every $M$ the set $\{\x\in\bar{\mathcal D}:W(\x)\le M\}$ is compact and at positive distance from the barrier.
\end{enumerate}
\end{lemma}

\begin{proof}
(a) $\Pi_T$ is a family of parallel lines. For $\Pi_R$ write $\x=\rho(\sin\phi,\cos\phi)$ with $0\le\phi<\alpha$. The point lies on the arc of label $\rho_f$ at time $\tau$ exactly when $G_R(\tau)=\rho\sin(\phi-\alpha-\tau)+\nu\tau$ vanishes, with $\rho_f=x\sin\theta+y\cos\theta$. $G_R$ is negative at $\tau=0$ and convex on $[0,\pi/2-\alpha+\phi)$, which contains every admissible $\tau$ because $\tau_s\le\pi/2-\alpha$; so each point lies on at most one admissible arc, and the Jacobian is $\nu-\rho_f$. The Jacobians of $\Pi_{RT}$ and $\Pi_S$ are affine in $s$. For $\Pi_{RT}$, let $P_s(\rho_f)=\Pi_R(\rho_f,\tau_s(\rho_f))=(x_s,y_s)$ be the switch point of the arc; then $P_s'=\partial_{\rho_f}\Pi_R+\tau_s'\partial_\tau\Pi_R$ with $\tau_s'=1/q$; the switch condition $\sigma=0$ reads $(1-x_s)\sin\theta_s=y_s\cos\theta_s$ and turns $\det[P_s',d]$ into $(\nu-\rho_f)(1+y_s/(q\rho_f))$, while $\det[d',d]=\nu(\nu-\rho_f)/q$. For $\Pi_S$, $\nu\sin\gamma-\sin\alpha$ decreases in $\rho$ down to $\nu\sin(\alpha+\mu)-\sin\alpha=\sin\mu\cos(\alpha+\mu)>0$ at $\rho^*$, while $\delta_S'<0$ and $\cos\delta_S\le\nu$, so the $s$-term is nonnegative.

For disjointness across families, glue the parameter domains along their shared edges: $\rho_f=\sin\alpha$, where $\Pi_T$ meets $\Pi_R$ and $\Pi_{RT}$ with $\tau_s=0$; the switch curve, between $\Pi_R$ and $\Pi_{RT}$; and the critical primary, whose last segment is the tributary from $Q_c$. The glued domain $D$ is a topological disc, and the glued map $\Pi$ is continuous and, by the positive Jacobians, an orientation-preserving local homeomorphism inside $D$. It maps $\partial D$ onto $\partial \mathcal D_R$ piece by piece: the usable part; the ray from $B$ to $Q_c$, whose re-exit radius $\rho_e=\rho_f/\cos\tau_e$ decreases from $\rho_c$ to $\nu$ as $\rho_f$ runs from $\rho_{f,c}$ to $\nu$; the sliding arc; the barrier, as $\rho\to\rho^*$; and the axis. On the axis, injectivity needs the contact height to increase along the whole sequence of labels: $\rho_f\in(0,\sin\alpha]$ for $\Pi_T$, $\rho_f\in[\sin\alpha,\rho_{f,c}]$ for $\Pi_{RT}$, and $\rho\in[\rho_c,\rho^*)$ for $\Pi_S$. Intersecting each segment with $x=0$ gives
\begin{gather*}
\bar y_T=\frac{\rho_f(\nu-\sin\alpha)}{\nu\cos\alpha},\qquad \bar y_{RT}=\arcsin\rho_f-\alpha+\frac{\rho_f(\nu-\rho_f)}{\nu\sqrt{1-\rho_f^2}},\\
\bar y_S=\cot\delta_S\Bigl(1-\frac{\sin\alpha}{\nu\sin(\alpha+\delta_S)}\Bigr),
\end{gather*}
and, with $d\rho/d\delta_S=-\cos\alpha/\sin^2(\alpha+\delta_S)$,
\[
\frac{d\bar y_{RT}}{d\rho_f}=\frac{(2-\rho_f^2)(\nu-\rho_f)}{\nu(1-\rho_f^2)^{3/2}},\qquad \frac{d\bar y_S}{d\rho}=\frac{\cos(\alpha+\delta_S)}{\nu}+\frac{\sin^2(\alpha+\delta_S)(\nu-\cos\delta_S)}{\nu\cos\alpha\sin^2\delta_S}.
\]
Both are positive, because $\rho_f\le\rho_{f,c}<\nu$ on $\Pi_{RT}$, and on $\Pi_S$ $\alpha+\delta_S<\pi/2$ and $\cos\delta_S\le\nu$. The heights agree at the junctions: $\bar y_T=\bar y_{RT}=\sin\alpha(\nu-\sin\alpha)/(\nu\cos\alpha)$ at $\rho_f=\sin\alpha$; $\bar y_{RT}(\rho_{f,c})=\bar y_S(\rho_c)$, because the critical primary ends on the tributary from $Q_c$; and $\bar y_S\to\cot(\alpha+\mu)=y_c$ as $\rho\to\rho^*$. So the contact height increases strictly from $0$ to $y_c$, and $\Pi$ is injective on $\partial D$. The number of preimages of a point of $\mathcal D_R$ equals the winding number of $\Pi(\partial D)$ around it, which is $1$; exhausting $D$ by the sublevels $\{W\le M\}$ handles the open edge at the barrier.

(b) On segments the costate is constant, since the costate equations have $\omega=0$ there. For $\Pi_S$, let $\lambda_0(\rho)=\psw(Q(\rho))$ be the sliding costate. Then $\lambda_0\cdot d_S=1$, which is $H=0$ in mode $T$, and $\lambda_0\cdot d_S'=0$, because $d_S'$ is the evader's heading turned by $90^\circ$ and $\lambda_0$ is parallel to that heading. So in the chart coordinates $(\rho,s)$ the function $W_N(\rho)+s$ has the derivatives of $\lambda_0$, and $\nabla W_R=\lambda_0$ on the whole segment. The same argument applies to $\Pi_{RT}$, with the costate at the switch, and to $\Pi_T$. On rotation arcs, implicit differentiation of $G_R$ gives $\nabla W_R=\e(\theta)/(\nu-\rho_f)$. In every case $H=0$ by construction. On rotation arcs $|\psi|=\rho_f>\sin\theta=|\cos\beta|$ before the switch, so $\sigma<0$; on segments $\sigma$ increases in retrograde time from $\sigma\ge0$ at the source, so $\sigma>0$ inside. The costate is continuous across every interface: across the switch curve it is a transition; across $\rho_f=\sin\alpha$, $\tau_s=0$; across the critical segment, the $\Pi_{RT}$ side carries the critical primary's costate and the $\Pi_S$ side the sliding costate at $Q_c$, which coincide because the critical primary meets the ray exactly at its switch, where $\sigma=0$. Near $B$, $\|\nabla W_R\|=1/(\nu-\rho_f)$ is unbounded.

(c) Under (A) every segment reaches the axis with $\sigma\ge0$ and $\sin\beta>0$. Equality needs a switch point on the axis: $x_s=\sin^2\theta-\nu(\theta-\alpha)\cos\theta=0$ means $\alpha=A(\theta)$, which under (A) happens only for $\alpha=\alpha_A$ and $\theta=\theta_m$, at height $y_s=\tan\theta_m$. That arc reaches the axis exactly at its switch and continues past it as its reversal segment. Prolonged past the axis, a segment keeps its costate, $H=0$ holds because the reversal term attains the maximum when $\sigma\ge0$, and $\sigma$ keeps increasing. By compactness and the positive Jacobians, the prolonged segments do not cross for a length $\eta$ that is uniform on $\{W_R\le M\}$. On the axis $\partial_xW_R<0$, and by continuity this persists on $S_\eta$; so for $x<0$, $W_R(x,y)>W_R(0,y)>W_R(-x,y)=W_L(x,y)$.

(d) $W=0$ on the usable part and at the apex by the strict-exit convention, and $W\le\tau\to0$ in the charts there. Near $B$ only rotation arcs occur: $\Pi_T$ starts at $\rho_f\le\sin\alpha$, and $\Pi_{RT}$ and $\Pi_S$ stay at positive distance from $B$. The point $\Pi_R(\rho_f,\tau)$ has radius $\sqrt{\rho_f^2+\nu^2\tau^2}$ and bearing $\alpha+\tau-\arctan(\nu\tau/\rho_f)$. If it is within $\varepsilon$ of $B$, then either $\rho_f\to\nu$ and the radius forces $\tau\to0$, or $\tau$ stays near $\tau_e(\rho_f)$; in the second case the point is near the re-exit point, at radius $\rho_e(\rho_f)\ge\rho_e(\nu-\varepsilon')>\nu$, which is impossible for small $\varepsilon$. So $W=\tau\to0$. At the barrier, the tributaries are ordered along the ray and the barrier is their limit as $\rho\to\rho^*$, so the labels of points near a barrier point tend to $\rho^*$ and $W\ge W_N(\rho)\to+\infty$. At $c$ both halves blow up. Compactness of the sublevels follows from the continuity of $W$ on $\mathcal D$ and this blow-up.
\end{proof}

\subsection{Two local devices}

\begin{lemma}[Guard on the nonusable ray]\label{lem:guard}
Fix $m$ with $0<m<\rho_c-\nu$, let $F$ bound $\|\dot\x\|$ on the region considered, and let $h\le m/(2F)$. At a state $\x_k$ on the right with $-\ell(\x_k)<Fh$ and $\rho_\parallel(\x_k)\ge\nu+m$, the guarded control is the edge mix $a_g=(-(1-s_g),-s_g)$ with
\[
s_g(\x_k)=\frac{\nu-\sin\alpha+m}{\rho_\parallel(\x_k)-\sin\alpha}\in(0,1].
\]
Held on $[kh,(k+1)h)$ against every evader control: (1) $\dot\ell\le-m/2$, so the state stays in $K$ and moves away from the ray; (2) rotation in place gives the same bound $\dot\ell\le-m/2$ at such states; (3) if $\x_k$ lies within $Fh$ of the sliding arc and $W_R\le M$ there, then $\Phi(\x,\nabla W_R(\x),a_g)\ge\max_a\Phi(\x,\nabla W_R(\x),a)-C(M)h$ on the whole interval.
\end{lemma}

\begin{proof}
For $\x$ in the interval, $\|\x-\x_k\|\le Fh$. Under the edge mix with parameter $s$ the worst evader control gives
\[
\dot\ell\le(\nu-\sin\alpha)-s\bigl(\rho_\parallel(\x)-\sin\alpha\bigr)\le(\nu-\sin\alpha)-s\bigl(\rho_\parallel(\x_k)-\sin\alpha\bigr)+sFh .
\]
With $s=s_g$ the right side is $-m+s_gFh\le-m/2$, which proves (1); for (2), $s=1$ gives $\dot\ell\le\nu-\rho_\parallel(\x)\le-m+Fh$. For (3): on the sliding arc $\sigma=0$, so $\Phi(\cdot,\nabla W_R,T)=\Phi(\cdot,\nabla W_R,R)$, and the maximum of the affine function $a\mapsto\Phi$ over $Q$ is attained on the whole $T$--$R$ edge, $a_g$ included. The map $\x\mapsto\Phi(\x,\nabla W_R(\x),a)$ is Lipschitz near the arc, uniformly in $a$, by Lemma~\ref{lem:W}(b), and the interval stays within $2Fh$ of the arc.
\end{proof}

The guard needs only $\rho_\parallel\ge\nu+m$, so it works all the way to $B^*$, where $W$ is unbounded.

\begin{lemma}[Exit near $B$]\label{lem:B}
There is $\kappa_0=\kappa_0(\nu,\alpha)>0$ such that, for $0<\kappa\le\kappa_0$, $\mathbf u_B=\nu(\cos\kappa\,\mathbf n_{\rm out}-\sin\kappa\,\e_r)$ and $r_B=\kappa^3$, from every state of $K$ within distance $r_B$ of $B$, under the constant evader control $\mathbf u_B$ and every pursuer control, the state leaves $K$ before time $C_B\kappa$, with $C_B=\pi(2+\nu/2+\pi/(4\nu))/\nu$.
\end{lemma}

\begin{proof}
Let $p=\rho_\parallel(\x)$ and $\ell=\ell(\x)$. In a ball $U_B$ around $B$ whose radius depends only on $\nu$ and $\alpha$, $K$ coincides with $\{\ell\le0\}$, and under $\mathbf u_B$
\[
\dot\ell=\nu\cos\kappa+v\sin\alpha+\omega p,\qquad \dot p=-\nu\sin\kappa-v\cos\alpha-\omega\ell .
\]
Let $s_0=\nu\sin\kappa$, $p_1=\nu\cos\kappa$, $\varepsilon=\kappa$, $\delta_1=c_0=\varepsilon s_0/2$, $m_0=(\nu-\sin\alpha)/(4\cos\alpha)$, and
\[
V=\ell-F(p)+\varepsilon H(p),\qquad F(p)=\frac{(p-p_1)_+^2}{2s_0},\qquad H(p)=\min\bigl(-(p-p_1),\delta_1\bigr).
\]
\emph{Step 1: $\dot V\ge c_0$ on $N=\{-s_0/2\le\ell\le0,\ p-p_1\le m_0s_0\}$.} $V$ is the minimum of two $C^1$ functions, and along any play $\dot V$ is, for almost every $t$, the derivative of an active branch, which is affine in $(v,\omega)$; so it suffices to check the vertices of the diamond. On the branch $p\ge p_1-\delta_1$, where $\dot V=\dot\ell-(F'+\varepsilon)\dot p$ and $0\le F'\le m_0$: rotation toward the evader, $\omega=-1$, gives $\dot V=(p_1-p)+(F'+\varepsilon)(s_0-\ell)\ge\varepsilon s_0$; reversal, $v=-1$, gives $\dot V\ge(p_1-\sin\alpha)-(m_0+\varepsilon)\cos\alpha\ge(p_1-\sin\alpha)/2$ for small $\kappa_0$; driving forward and rotation away give $\dot V>p_1$. On the branch $p\le p_1-\delta_1$, $\dot V=\dot\ell\ge\delta_1$.

\emph{Step 2: the state stays in $N\cap U_B$ until it exits.} Let $D_B=\varepsilon\delta_1-V(0)$. While the state is in $N\cap U_B$ and in $K$, $V(t)\ge V(0)+c_0t$, and since $F\ge0$, $\varepsilon H\le\varepsilon\delta_1$ and $\ell\le0$, we get $\ell(t)\ge-D_B+c_0t$ and $F(p)\le D_B$. So $\ell\ge-D_B$ and $p-p_1\le\sqrt{2s_0D_B}$, and the state stays in $N$ provided $D_B\le s_0/2$ and $D_B\le m_0^2s_0/2$; it moves at speed at most $3$, so it stays in $U_B$ for a time bounded below.

\emph{Step 3: the bound.} The first inequality gives $\ell>0$, an exit, before time $D_B/c_0$. At the start $\ell(0)\ge-r_B$ and $p(0)-p_1\le r_B+\nu(1-\cos\kappa)\le\kappa^2$, so $D_B\le(2+\nu/2+\pi/(4\nu))\kappa^3$ and $c_0\ge\nu\kappa^2/\pi$, whence $D_B/c_0\le C_B\kappa$. Every condition used holds for small $\kappa$, because $D_B$ is of order $\kappa^3$ while $s_0$ is of order $\kappa$.
\end{proof}

\subsection{The three guarantees}

\begin{proposition}[Evader]\label{prop:evader}
Let $\x_0\in \mathcal D$ and $\varepsilon>0$. There are $h_0,r,\eta>0$ such that, for $h<h_0$, the following sampled evader strategy $A_h$ forces exit before $W(\x_0)+\varepsilon$ against every pursuer control. A branch flag $j\in\{L,R\}$ starts with $R$ if $x_0\ge0$; it switches from $R$ to $L$ only at a sample with $x_k\le-\eta$, and back only at $x_k\ge\eta$. At the first sample within $r$ of $B$ (or of its mirror image when $j=L$), the evader holds $\mathbf u_B$ of Lemma~\ref{lem:B} (or its mirror image) from then on. Otherwise it holds $\mathbf u_k=-\nu\nabla W_j(\x_k)/\|\nabla W_j(\x_k)\|$. Hence $V_E\le W$ and $V_P\le W$.
\end{proposition}

\begin{proof}
Let $M=W(\x_0)+1$, take $r$ from Lemma~\ref{lem:B} with exit time $\varepsilon/3$, and $\eta$ from Lemma~\ref{lem:W}(c). Take $h_0$ with $Fh_0<r/2$, where $F$ bounds $\|\dot\x\|$ on $\{W\le M\}$. Between samples the state moves less than $r/2$, so until the first sample within $r$ of $B$ it stays at distance at least $r/2$ from $B$, and at that sample it is within $r$ of $B$, where Lemma~\ref{lem:B} applies. On the compact set $G=\{\x\in\bar{\mathcal D}_R\cup S_\eta:W_R\le M,\ \|\x-B\|\ge r/2\}$, $\nabla W_R$ is Lipschitz with some constant, and $\|\nabla W_R\|\ge1/\nu$ because $H=0$ forces $\nu\|\nabla W\|=1+\max_a\Phi\ge1$; so the heading field $\mathbf u^*=-\nu\nabla W_R/\|\nabla W_R\|$ is Lipschitz on $G$ with constant $L_u$. Let $\Gamma_0$ bound $\|\nabla W_R\|$ on $G$. On an interval with $j=R$ and the state in $G$, for every pursuer control $a$,
\begin{align*}
\frac{d}{dt}W_R(\x)&=\nabla W_R(\x)\cdot\mathbf u_k+\Phi(\x,\nabla W_R(\x),a)\\
&\le\nabla W_R\cdot\mathbf u^*(\x)+\max_a\Phi+\Gamma_0L_uFh=-1+C_1h,
\end{align*}
by $H(\x,\nabla W_R)=0$ and $\|\mathbf u_k-\mathbf u^*(\x)\|\le L_uFh$. This holds up to the nonusable ray between $B$ and $B^*$, where $H=0$ holds too; crossing that ray is an exit. When $j$ switches from $R$ to $L$ at $x_k\le-\eta$, Lemma~\ref{lem:W}(c) gives $W_L(\x_k)<W_R(\x_k)$, so the active value drops; between switches the state crosses a strip of width $2\eta$, so there are finitely many switches. Hence $W_j(\x(t))\le W(\x_0)-(1-C_1h)t$ while the state stays in $G$. The state leaves $G$ in one of three ways: it leaves $K$; a sample falls within $r$ of $B$, and Lemma~\ref{lem:B} gives exit within $\varepsilon/3$; or $W_j$ reaches $0$, on the usable part at distance at least $r/2$ from $B$ or at the apex, where the outward normal speed under the chart control is at least $\nu-\max(\sin\alpha,\rho)-O(h)>0$, so the state is already outside $K$. It cannot leave $G$ through the level $W_j=M$ or through the barrier, because $W_j$ decreases. So exit happens before $W(\x_0)+2\varepsilon/3$ for small $h$. $A_h$ fixes its control on each interval from past states only, so against a pursuer strategy it produces one play, and the bound applies to it.
\end{proof}

\begin{proposition}[Pursuer on the dart]\label{prop:pursuer}
Let $\x_0\in \mathcal D$ and $T<W(\x_0)$. There is $h_0>0$ such that, for $h<h_0$, the following sampled pursuer strategy $B_h$ keeps the state in $K$ on $[0,T]$ against every evader control. If $\x_k\in \mathcal D$ and $|x_k|>\eta'$, it holds a saddle vertex $a_k\in\arg\max_a\Phi(\x_k,\nabla W(\x_k),a)$; if $\x_k\in\mathcal D$ and $|x_k|\le\eta'$, it holds reversal. Here $\eta'\in(Fh,\eta]$ is a parameter, with $\eta$ from Lemma~\ref{lem:W}(c). If $\x_k\in\Hset$, it holds reversal. If the chosen control is $T$, $-\ell(\x_k)<Fh$ and $\rho_\parallel(\x_k)\ge\nu+m$, it holds the guarded mix of Lemma~\ref{lem:guard} instead (mirrored on the left). Hence $V_P\ge W$ and $V_E\ge W$.
\end{proposition}

\begin{proof}
Let $M=W(\x_0)+1$ and pick $\eta_0>0$ with $W(\x_0)-2\eta_0>T$. By Lemma~\ref{lem:W}(d), choose $r_0>0$ with $W<\eta_0$ on $\mathcal D\cap B_{r_0}(B)$, and $m\in(0,\rho_c-\nu)$ so small that the ray between $B$ and $\rho_\parallel=\nu+m$ lies in that ball. The set $G'=\{\x\in\bar{\mathcal D}:\eta_0\le W(\x)\le M\}$ is compact and avoids $B$, the usable part, the apex and the barrier; on it, together with the axis strips of Lemma~\ref{lem:W}(c), $\nabla W_R$ and $\nabla W_L$ are Lipschitz, and $\x\mapsto\Phi(\x,\nabla W(\x),a)$ is Lipschitz with constant $L_\Phi$, uniformly in $a$. On $[kh,(k+1)h)$, with the saddle vertex $a_k$ and every evader control,
\[
\begin{aligned}\frac{d}{dt}W(\x)&\ge-\nu\|\nabla W(\x)\|+\Phi(\x,\nabla W(\x),a_k)\\&\ge-\nu\|\nabla W\|+\max_a\Phi(\x,\nabla W(\x),a)-2L_\Phi Fh=-1-C_2h,\end{aligned}
\]
because $a_k$ maximizes $\Phi$ at $\x_k$ and $\|\x-\x_k\|\le Fh$. With the guarded mix the same bound holds by Lemma~\ref{lem:guard}(3); the guard replaces $T$ only near the sliding arc, since below $Q_c$ the saddle is already $R$. In the band $|x|\le\eta'$ both halves are defined and $W=\min(W_L,W_R)$. For the half extended past the axis, $\sigma\ge0$ by Lemma~\ref{lem:W}(c), so reversal maximizes $\Phi$. For the half on its own side, $\sigma\ge0$ too when $\alpha>\alpha_A$, because then rotation arcs switch at positive distance from the axis on $\{W\le M\}$. When $\alpha=\alpha_A$ this fails: rotation-mode points come arbitrarily close to the axis near $(0,\tan\theta_m)$, so no band carries a common saddle. But $\sigma$ is Lipschitz near the axis (Lemma~\ref{lem:W}(b),(c)) and $\sigma\ge0$ on it, so $\sigma\ge-C|x|$, and reversal falls short of $\max_a\Phi$ by at most $C|x|\le C\eta'$. So in the band each half obeys the bound with $-1-C_2h-C\eta'$, and so does their minimum, almost everywhere along the play. A step that crosses the axis starts with $|x_k|\le Fh<\eta'$, inside the band, where reversal is held; a step that starts outside the band stays on one side of the axis, where $W$ is the half whose saddle was chosen. From $G'$ the state cannot leave $K$ through the ray where $\rho_\parallel\ge\nu+m$ (Lemma~\ref{lem:guard}(1) and (2)); every other boundary point of $K$ near $G'$ has $W<\eta_0$, so the state must first drop below the level $\eta_0$. If $W$ rises above $M$ the bound applies again once it comes back down through $M$; if the state enters $\Hset$, Proposition~\ref{prop:holding} gives an even longer time. Hence $W(\x(t))\ge W(\x_0)-(1+C_2h+C\eta')t$ while $W\ge\eta_0$, and the state stays in $K$ at least until $W$ drops below $\eta_0$, which takes longer than $T$ for small $h$ and $\eta'$. $B_h$ fixes its control on each interval from past states, so it pairs with any evader strategy.
\end{proof}

The guard does not read the evader's control. So the bound holds with the pursuer reacting or not, which is why $V_E$ and $V_P$ coincide on $\mathcal D$.

\begin{proposition}[Holding]\label{prop:holding}
Let $\x_0\in\Hset$ and $T>0$. There is $h_0>0$ such that, for $h<h_0$, the strategy $B_h$ of Proposition~\ref{prop:pursuer} keeps the state in $K$ on $[0,T]$ against every evader control. Hence $V_P=V_E=+\infty$ on $\Hset$, $c$ and $B^*$ included.
\end{proposition}

\begin{proof}
Write $N_R(\x)=\mathbf n_R\cdot(\x-c)$ with $\mathbf n_R=(-\sin\mu,\cos\mu)$, the right barrier line's normal into $\Hset$, and $N_L$ for its mirror image, so that $\Hset=K\cap\{N_R\ge0,N_L\ge0\}$. Under reversal $\dot N_R=\mathbf n_R\cdot\mathbf u+\cos\mu\ge0$ for every evader control, and likewise for $N_L$; so reversal never lets the state cross either barrier line, and at $c$ it holds both faces at once. In $\Hset$ the guard is active only within $Fh$ of the rays above $B^*$, where $\rho_\parallel\ge\rho^*-Fh>\nu+m$; by Lemma~\ref{lem:guard}(1) the state does not cross the ray there. Under the guard's mix, $\dot N_R\ge s\,(g_R(\x)-\nu)$ with $g_R(\x)=x\cos\mu+y\sin\mu$. Here $g_R(B^*)=\nu$, $\nabla g_R$ is parallel to the barrier, and $\nabla g_R\cdot\e_r=\sin(\alpha+\mu)>0$, so $g_R\ge\nu$ on the ray above $B^*$. Hence $g_R-\nu\ge-C_3\|\x-B^*\|$ wherever the guard is on, and $N_R$ can decrease only on intervals that start within $C_4h$ of $B^*$, by at most $C_5h^2$ on each. Rotation toward the right ray does not affect $N_L$, because the left barrier is far from the right ray above $B^*$. So the state can leave $\Hset$ only across a barrier line within $C_6h$ of $B^*$ or its mirror image, and it enters $\mathcal D$ at a point where, by Lemma~\ref{lem:W}(d),
\[
W\ge M(h):=\inf\{W(\x):\x\in \mathcal D,\ \|\x-B^*\|\le C_6h\}\longrightarrow+\infty\qquad(h\to0).
\]
In $\mathcal D$, $B_h$ is the strategy of Proposition~\ref{prop:pursuer}, whose guard also works near $B^*$. Set $M=T+2$ and take $h$ so small that $M(h)>M$ and the estimates of Proposition~\ref{prop:pursuer} hold on $\{\eta_0\le W\le M\}$. From an entry point the state must come down through the level $M$ before it can exit, which takes time at least $(M-\eta_0)/(1+C_2h)>T$; every new entry is again at level at least $M(h)$. So no exit happens before $T$.
\end{proof}

\subsection{Proof of Theorem~\ref{thm:value} under (A)}

Let $\x_0\in \mathcal D$. By Proposition~\ref{prop:evader}, $V_E(\x_0)\le W(\x_0)+\varepsilon$, and, paired with any pursuer strategy, $A_h$ gives $V_P(\x_0)\le W(\x_0)+\varepsilon$. By Proposition~\ref{prop:pursuer}, $V_P(\x_0)\ge T$ and $V_E(\x_0)\ge T$ for every $T<W(\x_0)$. So $V_E=V_P=W$ on $\mathcal D$. By Proposition~\ref{prop:holding}, both values are $+\infty$ on $\Hset$. On the usable part and at the apex the evader exits at once, and at $B$ Lemma~\ref{lem:B} gives exit within any $\varepsilon$ with a constant control, so both values are $0=W$ there. Every bound is achieved by a sample-and-hold strategy that reads only past states, so the information pattern does not matter. \qed

\subsection{Proof of Theorem~\ref{thm:value} when only (A$'$) holds}

Three steps change.

\emph{Lemma~\ref{lem:W}(a).} The rotation arcs with $\rho_A<\rho_f<\rho_B$ reach the axis before they switch and are taken up to that crossing; $\rho_A$ and $\rho_B$ are the labels whose switch point lies on the axis. Along the axis the labels now run through $\Pi_T$, $\Pi_{RT}$ up to $\rho_A$, the crossing curve, $\Pi_{RT}$ from $\rho_B$, and $\Pi_S$. The heights still increase: along the crossing curve because $dy/d\tau_0=\nu(\sin\theta-\tau_0\cos\theta)/\sin^2\theta>0$ there, and at $\rho_A$ and $\rho_B$ the crossing and the switch coincide.

\emph{Lemma~\ref{lem:W}(c).} The right half extends past the axis along the rotation arcs themselves, which continue into $x<0$ until they switch. There $\partial_xW_R=-\Lambda\cos\theta<0$, so $W_L<W_R$ on the strip as before; only the clause $\sigma\ge0$ is dropped. The evader's argument needs nothing more.

\emph{Proposition~\ref{prop:pursuer}, axis strip.} On the rotation-mode stretch the pursuer plays the layer feedback: with $s=\min(1,|x|/\varepsilon)$, it rotates toward the evader at rate $s$ and reverses with the rest, $\omega=-s\sgn x$, $v=-(1-s)$. For $|x|\ge\varepsilon$ this is the rotation saddle. For $0<x<\varepsilon$, write $\nabla W_R(0,y)=(a,b)$ with $a=-\Lambda\cos\theta<0$, and $k=|a|-b/y>0$. Since $\dot x=u_x-sy$ and $\dot y=u_y+(1-s)+sx$, eliminating $s$ gives
\begin{equation}\label{eq:layer}
\frac{d}{dt}W(\x)+1=\Bigl[1+b\Bigl(u_y+1-\frac{u_x}{y}\Bigr)\Bigr]-k\,\dot x+O(\varepsilon).
\end{equation}
The bracket is at least $1-b\,\chi(y)\ge0$ by (A$'$), because $u_y-u_x/y\ge-\nu\sqrt{1+y^2}/y$ whenever $\|\mathbf u\|\le\nu$. The last term equals $-\frac{d}{dt}[k\min(|x|,\varepsilon)]$ up to an error bounded by $\varepsilon|k'(y)\dot y|$, so over any play it integrates to $O(\varepsilon(1+t))$. The case $x<0$ is the mirror image. The layer weight is computed at the last sample and held. Identity \eqref{eq:layer} holds for every $s\in[0,1]$, so a held weight costs nothing while the state stays on one side of the axis. On a step that crosses the axis the held rotation points toward the old side; such a step starts with $|x_k|\le Fh$, so its weight is $s\le Fh/\varepsilon$, and it changes the rate by at most $Cs\le CFh/\varepsilon$. Hence $W(\x(t))\ge W(\x_0)-t-C(\varepsilon+h/\varepsilon)(1+t)-Ch$. With $h\le\varepsilon^2$ every error term tends to $0$ with $\varepsilon$, which finishes as before. At the ends of the stretch, where $\sigma=0$ on the axis, $k\to0$ and the feedback joins the reversal played on the rest of the axis. \qed

\subsection{Proof of Proposition~\ref{prop:sharp}}\label{app:sharp}

\begin{lemma}[Axis test]\label{lem:axis}
At a crossing before the switch, let $\p_R=\nabla W_R=(a,b)$ with $a<0$, and $\p_t=(ta,b)$ for $|t|\le1$; these form $D^+W$, the segment between $\p_R$ and its mirror image. Then $\min_{|t|\le1}H(\p_t)=\min\bigl(0,1-b\,\chi(y)\bigr)$.
\end{lemma}

\begin{proof}
On the axis $H(\p_t)=1-\nu\sqrt{t^2a^2+b^2}+\max(b,|t||a|y)$. Rotation mode means $t_1=b/(|a|y)<1$. For $|t|\le t_1$ the maximum is $b$ and $H$ decreases in $|t|$. For $t_1\le|t|\le1$, $H$ is concave in $t$, so it stays above its smaller endpoint value. At $|t|=1$ that value is $H(\p_R)=0$; at $t_1$ it is $1+b-\nu b\sqrt{1+1/y^2}=1-b\,\chi(y)$.
\end{proof}

So (A$'$) holds exactly when $W$ passes the viscosity subsolution test $H\ge0$ on $D^+W$ along the axis. To locate (A$'$), write the crossing height as $y=\cot\psi_c$ and let $\upsilon=\pi/2-\theta-\psi_c$; the crossing comes before the switch exactly when $\upsilon\ge0$. In these variables
\begin{gather*}
(\nu-\rho_f)\bigl(1-b\,\chi(y)\bigr)\sin\psi_c\cos\psi_c=2\sin\tfrac{\upsilon}{2}\;g(\psi_c,\upsilon),\\
g=\nu\sin\psi_c\sin\bigl(\psi_c+\tfrac{\upsilon}{2}\bigr)-\cos\psi_c\cos\tfrac{\upsilon}{2},
\end{gather*}
so for $\upsilon>0$ (A$'$) holds at the crossing exactly when $g\ge0$. Where $\psi_c+\upsilon<\pi/2$, $g$ increases in both variables. For fixed $\alpha$, $y$ increases with $\tau_0$, so $\psi_c$ decreases as $\theta$ increases. The crossing is in rotation mode exactly when $A(\theta)\ge\alpha$; since $A'(\theta)=1-\sin\theta(1+\cos^2\theta)/(\nu\cos^2\theta)$ and the fraction increases with $\theta$, $A$ rises to a maximum and then falls, so the rotation-mode crossings fill an interval $[\theta_A,\theta_B]$, with $\upsilon=0$ at both ends. Also $A(\theta^*)=\alpha^*$, and $\theta^*$ lies past the maximum, because $\sin\theta^*(1+\cos^2\theta^*)=\nu\cos^2\theta^*(1+\cos^2\theta^*)>\nu\cos^2\theta^*$. If $\alpha\ge\alpha^*$, then $\theta_B\le\theta^*$, and every rotation-mode crossing has $\upsilon\ge0$ and $\psi_c\ge\pi/2-\theta_B\ge\pi/2-\theta^*$, so $g\ge g(\pi/2-\theta^*,0)=\nu\cos^2\theta^*-\sin\theta^*=0$. If $\alpha<\alpha^*$, then $\theta_B>\theta^*$, and just below $\theta_B$ the crossings have small $\upsilon>0$ and $\psi_c<\pi/2-\theta^*$, so $g<0$ and (A$'$) fails there. These crossings are genuine: $\rho_f\ge\sin\theta>\sin\alpha$, $\rho_f<\nu$ because $\tau_0<\tan\theta$, and the arc has not yet re-exited, because $\tan\tau_0/\tau_0\le\tan\theta/\tau_0=\nu/\rho_f$.

Finally, at a crossing where $b\,\chi(y)>1$, Lemma~\ref{lem:axis} gives $\p_{t_1}\in D^+W$ with $H(\p_{t_1})<0$. Let the evader hold the axial-chase control $\mathbf u=-\nu\p_{t_1}/\|\p_{t_1}\|=\nu(1,-y)/\sqrt{1+y^2}$ (written for the right half; on the left, its mirror image). Since $W(\x+\mathbf d)\le W(\x)+\p\cdot\mathbf d+o(\|\mathbf d\|)$ for every $\p\in D^+W$, $W$ then falls at rate at least $1-H(\p_{t_1})>1$ against every pursuer control. The value is a viscosity solution of the Isaacs equation wherever it is continuous, so it differs from $W$ near those points. \qed

\section{Proofs for the corrected synthesis}\label{app:corrected}

\subsection{Proof of Lemma~\ref{lem:gamma}}\label{app:gamma}

Three facts about $\Omega$ come first. $\theta\ge\alpha$, because $\theta=\alpha+\tau$ on a rotation arc. $\theta<\vartheta$, because the identity $\rho_f-\sin\theta=d\sin\delta$ (which follows from $x\sin\phi+y\cos\phi-\sin\phi=d\sin(\vartheta-\phi)$) gives $\sigma(\nabla U)=-\Lambda d\sin\delta$, which is negative before the switch. And $\sin\vartheta<\rho_f<\nu$: with $\gamma\le\alpha$ the polar angle of $\x$ measured from the axis, $\rho_f=\|\x\|\cos(\theta-\gamma)$ and $\sin\vartheta=\|\x\|\cos(\vartheta-\gamma)$, and cosine decreases on $[0,\pi/2]$. So $0<\delta<\vartheta<\pi/2$, and $\psw=\Lambda_s\e(\vartheta)$ with $\Lambda_s=1/(\nu-\sin\vartheta)$ is well defined.

Let $f_R=(\nu\cos\theta-y,\ x-\nu\sin\theta)$ be the forward velocity under rotation, and $f_T=(\nu\cos\vartheta,\ 1-\nu\sin\vartheta)$ the forward velocity under reversal with the evader aiming at $(1,0)$. Each branch of $H$ is $1$ plus a function homogeneous of degree one, so $\nabla U\cdot f_R=\psw\cdot f_T=-1$, and with $\Delta\p=\psw-\nabla U$,
\begin{equation}\label{eq:fRfT}
\Delta\p\cdot f_R=\frac{\nu(1-\cos\delta)}{\nu-\sin\vartheta},\qquad \Delta\p\cdot f_T=\frac{d\sin\delta-\nu(1-\cos\delta)}{\nu-\rho_f}.
\end{equation}
$\Delta\p$ points from the strip side to the rotation side of $\Gamma$, because $V-U$ increases across $\Gamma$. Inequality \eqref{eq:star} holds because its left side is below $\tan(\vartheta/2)=y/(d+1-x)<y/d$, while $(1-x)(1-2x)+y^2\ge1-3y\tan\alpha+y^2>y$ for $\tan\alpha<1/3$, and $\alpha<\alpha^*(1)<10.4^\circ$.

\emph{Part 1.} $\Delta\p\cdot f_R>0$, so forward rotation at $\Gamma$ points into the rotation side, and backward arcs cross only into the strip; an arc that has crossed cannot cross back. Nor can it go round $\Gamma$: at the bottom $\Gamma$ starts on the axis, where old arcs are cut; at the top the strip is closed either by an old reversal segment, which a rotation arc does not enter before its switch, or, in case~E, by the boundary of the cone.

\emph{Part 2.} By \eqref{eq:star}, $d\sin\delta>\nu(1-\cos\delta)$, so $\Delta\p\cdot f_T>0$: forward reversal runs into $\Gamma$ from the strip side. Along the line from $P(\xi)=\Gamma(\xi)$, $Q=P+s\,\mathbf d_\Gamma$ with $\mathbf d_\Gamma=-f_T$. The direction $\mathbf d_\Gamma$ depends on $\xi$ only through $\vartheta$, and $\partial_\vartheta\mathbf d_\Gamma\times\mathbf d_\Gamma=\nu(\nu-\sin\vartheta)$, so the Jacobian of $(\xi,s)\mapsto Q$ is affine in $s$:
\[
(\nu-\rho_f)\,\|\Delta\p\|\,\operatorname{Jac}(s)=d\sin\delta-\nu(1-\cos\delta)+\frac{\nu s}{d}\bigl[(d-\cos\vartheta)\sin\delta-\nu(1-\cos\delta)\bigr].
\]
At $s=0$ it is positive by \eqref{eq:star}. At the axis, $s=x/(\nu\cos\vartheta)$, it equals $(1+k_x)\bigl[(d-x\cos\vartheta)\sin\delta-\nu(1-\cos\delta)\bigr]$ with $k_x=x/(1-x)$, again positive by \eqref{eq:star}. So $\operatorname{Jac}>0$ along the whole line.

\emph{Part 3.} $d\bar y/d\xi=\operatorname{Jac}(s_{\rm axis})/(\nu\cos\vartheta)>0$.

\emph{Part 4.} Since $\max(|p_y|,|L|)\ge-L$, $H\ge\widetilde H=1-\nu\|\p\|-L$, which is concave in $\p$. $\widetilde H$ vanishes at both ends of the segment, because $L(\nabla U)=-\Lambda\rho_f$ and $L(\psw)=-\Lambda_s\sin\vartheta$. So $H\ge\widetilde H\ge0$ on the segment.

\emph{Part 5.} In the variables of Appendix~\ref{app:sharp}, dividing $g$ by $\sin\psi_c$ and using $\cot\psi_c=\tan(\theta+\upsilon)=\nu\tau_0/\sin\theta$ gives
\[
g=-\frac{\nu\sin\psi_c\cos(\upsilon/2)}{\sin\theta}\,\Phi(\theta),\qquad \Phi(\theta)=\tau_0-\sin\theta\cos\theta+\sin^2\theta\tan\tfrac{\upsilon}{2},
\]
so for $\upsilon>0$ the crossing fails exactly when $\Phi>0$. Along the crossings $y$ increases, because $\tau_0<\tan\theta$, so $\upsilon'>-1$; also $\upsilon<\pi/2$. Hence
\[
\Phi'=2\sin^2\theta+\sin2\theta\tan\tfrac{\upsilon}{2}+\tfrac12\sin^2\theta\sec^2\tfrac{\upsilon}{2}\,\upsilon'>\sin^2\theta .
\]
At the lowest crossing $\theta_A$, where $\upsilon=0$, $\Phi=\sin\theta_A(\sin\theta_A-\nu\cos^2\theta_A)/(\nu\cos\theta_A)<0$, since $\theta_A<\theta^*$; at the top crossing $\Phi>0$, since $\theta_B>\theta^*$. So $\Phi$ has exactly one zero, at $y_e$.

\emph{Part 6.} In $\Omega$ the field \eqref{eq:gamma} is smooth and nonzero, since $\Delta\p=0$ only where $\delta=0$. By Part 3, $\bar y$ increases strictly along every integral curve in $\Omega$, so $\Gamma$ has no closed orbit and no limit point inside $\Omega$, and it must leave $\Omega$ through its boundary. By Lemma~\ref{lem:W}(a) and its version under (A$'$), that boundary consists of the usable part, the ray from $B$ to $Q_c$, the switch curve, and the axis between the extreme crossings. Moreover $U$ increases along $\Gamma$: since $\Gamma'=(-\Delta p_y,\Delta p_x)/\|\Delta\p\|$,
\[
\frac{dU}{d\xi}=\nabla U\cdot\Gamma'=\psw\cdot\Gamma'=\frac{\psw\times\nabla U}{\|\Delta\p\|}=\frac{\Lambda_s\Lambda\sin\delta}{\|\Delta\p\|}>0,
\]
because $\e(\vartheta)\times\e(\theta)=\sin\delta$. So $U\ge U(J)>0$ on $\Gamma$, and since $U\to0$ at $B$, at the apex and on the usable part (Lemma~\ref{lem:W}(d)), $\Gamma$ stays at positive distance from all three. After $J$, $y\ge\bar y>y_e$ along $\Gamma$, because the reversal lines run down to the left; on the axis above $y_e$, Part 5 gives $b\,\chi>1$, so $\Delta p_y=1/\chi-b<0$ and the field has positive $x$-component: $\Gamma$ cannot return to the axis. The old reversal segments from the switch curve below the crossings land under $y_e$, while the last line from $\Gamma$ lands above $y_e$. So $\Gamma$ ends on the switch curve above the crossings or on the ray between $B$ and $Q_c$, and in the second case $\rho_E>\nu$.

\emph{The end point $Z$.} On the ray the field stays nondegenerate, since $\delta>0$ at $E$. At the switch curve $\delta\to0$ and \eqref{eq:gamma} must be continued. With the identity $\rho_f-\sin\theta=d\sin\delta$ above, $\Lambda_s-\Lambda=\Lambda_s\Lambda(\sin\vartheta-\rho_f)=\Lambda^2\delta(\cos\theta-d)+O(\delta^2)$, so
\[
\Delta\p=\delta\,\mathbf q+O(\delta^2),\qquad \mathbf q=\Lambda\,\e'(\theta)+\Lambda^2(\cos\theta-d)\,\e(\theta),\qquad \e'(\phi)=(\sin\phi,\cos\phi).
\]
Since $\e'\perp\e$, $\|\mathbf q\|^2=\Lambda^2+\Lambda^4(\cos\theta-d)^2\ge\Lambda^2$: $\|\Delta\p\|/\delta\to\|\mathbf q\|\ge\Lambda>0$, and the field extends continuously to the switch curve with the value $\mathbf q^\perp/\|\mathbf q\|$, where $\mathbf v^\perp=(-v_y,v_x)$.

The switch curve is the level set $\delta=0$, and $\Gamma$ crosses it transversally. Indeed $\nabla\vartheta=\e'(\vartheta)/d$, and differentiating the arc equation $x\cos\theta-y\sin\theta+\nu(\theta-\alpha)=0$ gives $\nabla\theta=\Lambda\,\e(\theta)$, so $\nabla\delta=\e'(\vartheta)/d-\Lambda\,\e(\theta)$. Since $\e^\perp=-\e'$ and $\e'^\perp=\e$, $\mathbf q^\perp=\Lambda\,\e(\theta)-\Lambda^2(\cos\theta-d)\,\e'(\theta)$, and along $\Gamma$
\[
\frac{d\delta}{d\xi}=\nabla\delta\cdot\Gamma'=\frac{\nabla\delta\cdot\mathbf q^\perp}{\|\mathbf q\|}+O(\delta)=-\frac{\Lambda^2}{\|\mathbf q\|}\Bigl(\frac{\cos\theta-d}{d}+1\Bigr)+O(\delta)=-\frac{\Lambda^2\cos\theta}{d\,\|\mathbf q\|}+O(\delta).
\]
The limit is negative, because $\theta<\pi/2$. So $\delta$ decreases along $\Gamma$ at a rate bounded below near the switch curve, $\Gamma$ reaches it in finite length at a single point $Z$, with tangent $\mathbf q^\perp/\|\mathbf q\|$, and the angle $\gamma_Z$ between $\Gamma$ and the switch curve satisfies $\sin\gamma_Z=\Lambda^2\cos\theta/(d\,\|\mathbf q\|\,\|\nabla\delta\|)>0$, with $\|\nabla\delta\|^2=d^{-2}+\Lambda^2$.

The strip chart's Jacobian is bounded below near $Z$. By Part~2, $\operatorname{Jac}$ is affine in $s$, and as $\delta\to0$, with $\|\Delta\p\|=\delta\|\mathbf q\|+O(\delta^2)$,
\[
\operatorname{Jac}(0)\to\frac{d\,\Lambda}{\|\mathbf q\|},\qquad \operatorname{Jac}(s_{\rm axis})\to\frac{(1+k_x)(d-x\cos\vartheta)\,\Lambda}{\|\mathbf q\|},
\]
both positive: by \eqref{eq:star}, $d(d-x\cos\vartheta)=(1-x)(1-2x)+y^2\ge1-3y\tan\alpha+y^2>y$, since $x\le y\tan\alpha$ and $\tan\alpha<1/3$. So $V$ is $C^{1,1}$ on the strip side near $Z$. These formulas agree with the computed curves: for $(0.9,5^\circ)$, $(0.9,6^\circ)$, $(0.95,7^\circ)$ and $(0.85,4^\circ)$ they give $d\delta/d\xi$ to within $10^{-3}$, angles $\gamma_Z$ of $10.2^\circ$, $13.1^\circ$, $14.0^\circ$ and $9.0^\circ$, and $\operatorname{Jac}(0)$ between $0.37$ and $0.58$, as measured on $\Gamma$. If $\Gamma$ ends exactly at $Q_c$, the switch-curve stretch of $G$ is empty, $Z=E=Q_c$ and $\rho_0=\rho_c=\rho_E$; both descriptions give the same lines and values, and the arguments near $Z$ and near $E$ apply at $Q_c$.

\emph{Part 7.} On the axis $\Delta p_y=1/\chi-b=(1-b\,\chi)/\chi$. By the identity of Appendix~\ref{app:sharp} and the formula for $g$ in Part 5, $1-b\,\chi$ is a positive multiple of $-\Phi$ near $y_e$, and $\Phi'>0$, so $\partial_y\Delta p_y(J)<0$. Also $\Delta p_x(J)=\Lambda_s\sin\delta/\sin\theta>0$. Along $\Gamma$, $x_\Gamma'=-\Delta p_y/\Delta p_x$, which vanishes at $J$, and $x_\Gamma''(y_e)=\kappa_J=-\partial_y\Delta p_y(J)/\Delta p_x(J)>0$. \qed

\subsection{Proof of Theorem~\ref{thm:corrected}}

The proof runs through the steps of the proof of Theorem~\ref{thm:value}. Constants $C$ depend on $\nu$, $\alpha$ and a sublevel bound $M$, never on $h$ or on the small parameters $\eta$, $\varepsilon$, $r_Z$; where a ratio of small parameters enters, such as $h/\varepsilon$, it is written out.

\paragraph{Step 1: charts (Lemma~\ref{lem:W}(a))} The right half of the dart is the disjoint union of the images of: $\Pi_T$; $\Pi_R$, each arc taken up to its first contact with $\Gamma$, the axis, its switch or its re-exit; $\Pi_{RT}$ with labels in $(\sin\alpha,\rho_A]$, and in case~S also in $[\rho_Z,\rho_{f,c}]$, where $\rho_Z$ is the label of the rotation arc whose switch point is $Z$; the strip chart $(\xi,s)\mapsto\Gamma(\xi)+s\,\mathbf d_\Gamma$; and the tributaries, $\Pi_S$ in case~S or those of the ray from $E$ in case~E. The Jacobians are positive: for the old charts by Lemma~\ref{lem:W}(a), for the strip chart by Lemma~\ref{lem:gamma}, Part 2, and for the tributaries from $E$ by the formula for $J_S$, whose proof uses only $\rho<\rho^*$. Glue the parameter domains along shared edges. $\Pi_R$ meets the strip chart along $\Gamma$: each arc meets $\Gamma$ at most once (Part 1), and each point of $\Gamma$ lies on exactly one arc, because $\Gamma\subset\Omega$. The strip chart meets $\Pi_{RT}$ along the old segment from $Z$, or the tributary chart along the tributary from $E$; both sides carry the costate $\psw$ of the common source. The boundary of the glued disc maps injectively onto the boundary of the half-dart: the usable part; the ray from $B$ up to $Q_c$ or $E$ through the re-exit points (in case~E the arcs that re-exit between $B$ and $E$ never meet $\Gamma$, because that stretch of the ray borders only the rotation side); the sliding arc; the barrier; and the axis, where the contact heights increase through $\Pi_T$, $\Pi_{RT}$ up to $\rho_A$, the crossings up to $y_e$, the strip lines (Part 3), and then $\Pi_{RT}$ from $\rho_Z$ and $\Pi_S$, or the tributaries from $E$ ($\bar y_S$ increases for every $\delta_S\ge\mu$). The degree argument applies.

\paragraph{Step 2: gradient (Lemma~\ref{lem:W}(b))} In the strip chart $\partial_sV=1=\psw\cdot\mathbf d_\Gamma$, $\partial_\xi V=\nabla U\cdot\Gamma'=\psw\cdot\Gamma'$ by \eqref{eq:gamma}, and $\psw\cdot\partial_\vartheta\mathbf d_\Gamma=0$; so $\nabla V=\psw(\Gamma(\xi))$ along each line, and likewise on the tributaries from $E$. Hence, on the finite part of the dart, $\widetilde W$ is $C^1$ off $\Gamma$, the front axis, $B$ and their mirror images, $H=0$ holds classically there, and $\nabla\widetilde W$ is Lipschitz on compact sets away from them. The axis kink is treated in Step 3. Along a line from a point of $G$, $L$ rises at rate $\Lambda_s\cos\vartheta$ in retrograde time from $-\Lambda_s\sin\vartheta$ and is still negative at the axis, where it equals $-\Lambda_s\bar y\cos\vartheta$. So at retrograde time $s$,
\[
\sigma(\x,\nabla V)=\Lambda_s\cos\vartheta\;s\quad(s\ge0),\qquad H(\x,\nabla V)=\Lambda_s\cos\vartheta\,|s|\quad(s<0),
\]
the second on the forward continuation past $G$. The lines are in reversal mode once they leave $G$ and reach the axis with $\sigma>0$, except the degenerate line at $J$.

\paragraph{Step 3: local structure (Lemma~\ref{lem:W}(c))}
\begin{enumerate}[label=(\alph*)]
\item \emph{Around $\Gamma$.} $U$ and $V$ are $C^{1,1}$ near $\Gamma$, agree on $\Gamma$, and $\nabla V-\nabla U=\Delta\p=\|\Delta\p\|\,\mathbf n$, with $\mathbf n$ the unit normal pointing to the rotation side. With $\operatorname{dist}_\Gamma$ the distance to $\Gamma$, Taylor's formula gives $U-V\ge\|\Delta\p\|\operatorname{dist}_\Gamma-C\operatorname{dist}_\Gamma^2$ on the strip side and $V-U\ge\|\Delta\p\|\operatorname{dist}_\Gamma-C\operatorname{dist}_\Gamma^2$ on the rotation side. Away from $Z$, $\widetilde W=\min(U,V)$ on a neighbourhood of every point of $\Gamma$.
\item \emph{Along the axis.} $\partial_xU=-\Lambda\cos\theta<0$ at the crossings and $\partial_xV=-\Lambda_s\cos\vartheta<0$ at the strip lines, so the right half decreases in $x$ near the axis. $U$ continues past the axis along its rotation arcs and $V$ along its lines, both as $C^1$ solutions of $H=0$, on a strip of uniform width. So near every axis point other than $J$, $\widetilde W$ is the minimum of the two halves, with the left one smaller where $x<0$.
\item \emph{At $J$.} Let $V^+$ be $V$ on $\{y>y_e\}$. Near $J$, $\widetilde W=\min(U_R,V^+_R,U_L,V^+_L)$, and on the domain of each of the four, $\widetilde W$ is at most that function. $V$ must be cut at $y_e$: its continuation below $J$ lies under $U$, but its family ends on the reversal line from a point of the usable part, across which it would jump up to $U$. Step~4 uses $V$ only within distance $\eta$ of the strip. Below $J$ that region lies between the axis and the continuation of $\Gamma$, which by Part~7 has width $O(\eta^2)$ there, so $V$ lies at most $C\eta^2$ below $\widetilde W$.
\item \emph{What rotation costs.} Rotation toward the evader's side gives an active branch the deficit $\max_a\Phi-\Phi({\rm rotation})=\sigma_+$. On the strip side within distance $\eta$ of $\Gamma$ the active branch is $V$, with $\sigma\le C\eta$ by Step~2; on the rotation side it is $U$, with $\sigma<0$.
\end{enumerate}

\paragraph{Step 4: the evader's guarantee (Proposition~\ref{prop:evader})} Let $\x_0\in\mathcal D$ and $\varepsilon>0$, set $M=\widetilde W(\x_0)+1$, take $r$ from Lemma~\ref{lem:B} with exit time $\varepsilon/3$, then $r_Z>0$ small, then $\eta\in(0,\eta_Z]$, where $\eta_Z>0$ depends on $r_Z$, and last $h\le\min\{\eta,r,r_Z\}/(2F)$. The small parameters are chosen in this order. Constants written $C$ depend on $M$, $\nu$, $\alpha$ and $r$ only; constants written $C_Z$ may also depend on $r_Z$; none depends on $\eta$ or $h$. As in Proposition~\ref{prop:evader}, the state stays at distance at least $r/2$ from $B$ until the first sample within $r$ of $B$. The evader works with the four branches $U_R$, $V_R$, $U_L$, $V_L$. For a branch $j$, let $A(j)$ be the closed set where it equals $\widetilde W$ and $N_\lambda(j)$ its $\lambda$-neighbourhood. By Steps 2 and 3, for $\eta\le\eta_Z$, on $N_{2\eta}(j)\cap\{\widetilde W\le M,\ \|\x-B\|\ge r/2,\ \|\x-Z\|\ge r_Z/2\}$: (i) $W_j$ is $C^1$ with Lipschitz gradient and $H(\x,\nabla W_j)\le C_Z\eta$, with equality to $0$ except on the forward continuation of $V$ past $G$; (ii) $\widetilde W\le W_j+C_Z\eta^2$ (across $\Gamma$ by Step 3(a); across the axis because $\widetilde W(\x)\le\widetilde W(0,y)\le W_j(0,y)+C\eta^2<W_j(\x)+C\eta^2$; near $J$ by Step 3(c)).

\emph{Near $Z$.} In case~S the jump $\Delta\p$ vanishes at $Z$, so near $Z$ the two branches are not separated at a definite rate and the bounds of (i) and (ii), which use a lower bound on $\|\Delta\p\|$, are lost. The strip chart itself stays regular: its Jacobian has positive limits at $Z$ (Part~6). The evader switches to the branch $U$ at the first sample within $r_Z$ of $Z$ and keeps it until the first sample outside the ball of radius $2r_Z$; since $Fh<r_Z/2$, in between the state stays within $5r_Z/2$ of $Z$, and outside these periods it stays at distance at least $r_Z/2$ from $Z$. In the ball of radius $3r_Z$, $U$ is $C^1$ with Lipschitz gradient and $H=0$, and $\widetilde W\le U+Cr_Z^2$, because $V$ and $U$ are $C^{1,1}$ on the strip side near $Z$ and agree to first order at $Z$. Here $C$ does not depend on $r_Z$: the strip chart's Jacobian has positive limits at $Z$ (Part~6) and the charts have bounded derivatives, so the $C^{1,1}$ bounds are uniform in a fixed neighbourhood of $Z$. Each switch to $U$ costs at most $Cr_Z^2$, and between two switches to $U$ the state travels at least $r_Z/2$, from inside the ball of radius $r_Z+Fh$ to outside the ball of radius $2r_Z$; so these costs add up to at most $Cr_Z(1+Ft)$. Outside the ball of radius $r_Z/2$, $\|\Delta\p\|$ is bounded below by a constant that depends on $r_Z$, and the continuation of $V$ past $\Gamma$ is a local diffeomorphism on a neighbourhood whose width depends on $r_Z$; this fixes $\eta_Z$ and the constants $C_Z$ in (i) and (ii). So what shrinks with $r_Z$ is the admissible width $\eta_Z$, and the constants in (i) and (ii) may grow, while the constant in the switching cost $Cr_Z^2$ does not.

\emph{Strategy $A_h$.} The evader carries a branch label $j$, starting with a branch that equals $\widetilde W$ at $\x_0$, and the terminal flag of Proposition~\ref{prop:evader}. At a sample $\x_k$ outside $N_\eta(j)$ it relabels $j$ by a branch that equals $\widetilde W$ at $\x_k$; otherwise it holds $\mathbf u_k=-\nu\nabla W_j(\x_k)/\|\nabla W_j(\x_k)\|$.

\emph{Estimate.} While $j$ is held, the state stays in $N_{\eta+Fh}(j)$, so as in Proposition~\ref{prop:evader}, $\frac{d}{dt}W_j\le-1+C_Z(\eta+h)$; while $U$ is held near $Z$, $\frac{d}{dt}U\le-1+Ch$. A relabelling moves the active value from $W_j(\x_k)$ to $\widetilde W(\x_k)\le W_j(\x_k)+C_Z\eta^2$, and after it the state must travel $\eta$ before the next one. So by time $t$ there are at most $1+Ft/\eta$ relabellings, and
\begin{align*}
W_j(\x(t))&\le\widetilde W(\x_0)-t+C_Z(\eta+h)t+C_Z\eta^2\Bigl(1+\frac{Ft}{\eta}\Bigr)+Cr_Z(1+Ft)\\
&\le\widetilde W(\x_0)-t+C_Z(\eta+h)(1+t)+Cr_Z(1+t),
\end{align*}
with $\widetilde W(\x(t))\le W_j(\x(t))+C_Z\eta^2$. The rest of Proposition~\ref{prop:evader} applies with $W_j$ in place of $W_R$: the state leaves $K$, or a sample falls within $r$ of $B$ and Lemma~\ref{lem:B} finishes, or the active value reaches $0$ at the usable part, where only $U$ is active. Choose $r_Z$ so small that $Cr_Z(1+M)<\varepsilon/6$, and then $\eta$ and $h$ so small that $C_Z(\eta+h)(1+M)+C_Z\eta^2<\varepsilon/6$; then exit comes before $\widetilde W(\x_0)+\varepsilon$.

\paragraph{Step 5: the pursuer's guarantee (Proposition~\ref{prop:pursuer})} Let $\x_0\in\mathcal D$ and $T<\widetilde W(\x_0)$. Choose $\eta_0$, $r_0$ and $m$ as in Proposition~\ref{prop:pursuer}, with $m<\rho_E-\nu$ in case~E. By Part~7 of Lemma~\ref{lem:gamma}, near $J$ the curve $\Gamma$ is a graph $x=x_\Gamma(y)$, increasing for $y_e\le y\le y_e+\delta_0$, and by Part~6 the rest of $\Gamma$ has $x\ge d_0>0$. Choose $\varepsilon\le d_0$, define $\delta_\varepsilon$ by $x_\Gamma(y_e+\delta_\varepsilon)=\varepsilon$, so that $\delta_\varepsilon=O(\varepsilon^{1/2})$ by Part~7, and take $\eta=\varepsilon/4$ and $h\le\min\{\eta/(2F),\varepsilon^2\}$. All small parameters are thus slaved to $\varepsilon$. Let $[y_A,y_{\rm top}]$ be the heights of the rotation-mode crossings. At a sample $\x_k\in\mathcal D$, the strategy $B_h$ holds:
\Needspace{6\baselineskip}
\begin{enumerate}
\item \emph{Layer}: if $|x_k|<\varepsilon$ and $y_A\le y_k\le y_e+\delta_\varepsilon$, rotation toward the evader's side at rate $s=|x_k|/\varepsilon$ and reversal with the rest;
\item \emph{Band}: otherwise, if $\x_k$ lies on the strip side of $\Gamma$ within distance $\eta$ of it, rotation toward the evader's side;
\item \emph{Otherwise} the saddle vertex of $\nabla\widetilde W(\x_k)$.
\end{enumerate}
At a sample $\x_k\in\Hset$ it chooses reversal. Last, in $\mathcal D$ and in $\Hset$ alike, the guard overrides the choice, as in Proposition~\ref{prop:pursuer}: if the chosen control is reversal, $-\ell(\x_k)<Fh$ and $\rho_\parallel(\x_k)\ge\nu+m$, it holds the guarded mix of Lemma~\ref{lem:guard} instead (mirrored on the left). So the order of precedence is: guard, then the holding rule or rules 1--3 in that order. The guard is needed on $\Hset$: against plain reversal, an evader on a ray above $B^*$ that moves along $\mathbf n_{\rm out}$ leaves at rate $\nu-\sin\alpha>0$. It never acts under rules 1 and 2, which do not choose plain reversal.

\emph{Derivative along a play.} $\widetilde W$ is locally Lipschitz on $\mathcal D$. Near every point other than $J$, $Z$ and $E$ it is the minimum of the branches active there, and on a neighbourhood it is at most each of them (Step 3). So for almost every $t$, $\frac{d}{dt}\widetilde W(\x(t))$ equals $\frac{d}{dt}W_j(\x(t))$ for every branch $j$ active at $\x(t)$; on the set of times at which $\x(t)$ is one of the three points, $\widetilde W(\x(t))$ is constant, so its derivative vanishes almost everywhere there. An active branch satisfies $H=0$, so against every evader control
\[
\frac{d}{dt}W_j(\x)\ge-1-\varpi_j,\qquad \varpi_j=\max_{a\in Q}\Phi(\x,\nabla W_j,a)-\Phi(\x,\nabla W_j,a_k).
\]
Under rule 3, $\varpi_j\le2L_\Phi Fh$ as in Proposition~\ref{prop:pursuer}, with Lemma~\ref{lem:guard}(3) on the sliding arc; next to $\Gamma$ on the rotation side the saddle is rotation, and if the state crosses into the strip within the step, Step 3(d) gives $\varpi_j\le CFh$. Under rule 2, $\varpi_j\le C(\eta+Fh)$ for $V$ and $\varpi_j=0$ for $U$; band points lie at distance at least $3\varepsilon/4$ from the axis, so the state cannot reach the other side within a step; in case~E the band reaches the ray near $E$, where rotation is the control of Lemma~\ref{lem:guard}(2), so the state does not cross the ray. Under rule 1 with $V$ active (the strip near $J$ or its mirror image), $\varpi_j=s\sigma\le C\varepsilon$, since there $\sigma\le Cx_\Gamma(y)$; this holds for any held weight $s\le1$. Under rule 1 with $U$ active, identity \eqref{eq:layer} holds for every $s$:
\[
\frac{d}{dt}U+1=\Bigl[1+b_U\Bigl(u_y+1-\frac{u_x}{y}\Bigr)\Bigr]-k\,\frac{d|x|}{dt}+O(\varepsilon),
\]
with $(a_U,b_U)=\nabla U(0,y)$ and $k=|a_U|-b_U/y>0$; the bracket is at least $1-b_U\,\chi(y)$, which is $\ge0$ below $y_e$ by Part~5 of Lemma~\ref{lem:gamma} and $\ge-C\delta_\varepsilon$ up to $y_e+\delta_\varepsilon$. The last term is absorbed by the potential
\[
\Psi(\x)=k(y)\Bigl(\min(|x|,\varepsilon)-\min\bigl(x_\Gamma(y),\varepsilon\bigr)\Bigr)_+\qquad(y_A\le y\le y_e+\delta_\varepsilon),
\]
with $x_\Gamma=0$ for $y\le y_e$ and $\Psi=0$ elsewhere. $\Psi$ is Lipschitz, because $k(y_A)=0$ and $x_\Gamma=\varepsilon$ at $y_e+\delta_\varepsilon$, and $0\le\Psi\le C\varepsilon$. It vanishes on the strip near $J$ and its mirror image, so $\frac{d}{dt}\Psi=0$ almost everywhere while $V$ is active. Where $U$ is active and $|x|<\varepsilon$, $\frac{d}{dt}\Psi=k\frac{d|x|}{dt}+O(\varepsilon+\delta_\varepsilon)$, because $k'$ and $x_\Gamma'=O(\delta_\varepsilon)$ enter only through $\dot y$; where $U$ is active and $|x|\ge\varepsilon$, $s=1$, $\varpi_j=0$ and $\frac{d}{dt}\Psi=O(\varepsilon+\delta_\varepsilon)$. The weight $s$ is computed at the sample and held. The identity above holds for every $s$, so holding it costs nothing while the state stays on one side of the axis; on a step that crosses the axis, $|x_k|\le Fh$, the held rotation points to the old side with weight $s\le Fh/\varepsilon$, which changes the rate by at most $CFh/\varepsilon$. A control held across a change of rule is covered too: the identity is valid for every edge control, the band bound needs only that the state lies within $\eta+Fh$ of $\Gamma$, and rule 3 already allows $2L_\Phi Fh$. In every case, for almost every $t$,
\[
\frac{d}{dt}\Bigl[\widetilde W(\x(t))+\Psi(\x(t))\Bigr]\ge-1-C(\varepsilon+\delta_\varepsilon+\eta+h+h/\varepsilon).
\]
Integrating, $\widetilde W(\x(t))\ge\widetilde W(\x_0)-t-C(\varepsilon+\delta_\varepsilon+\eta+h+h/\varepsilon)t-C\varepsilon$, and with the choices above the error is $O(\varepsilon^{1/2})(1+t)$. The rest of Proposition~\ref{prop:pursuer} applies: points of the ray with $\rho_\parallel\ge\nu+m$ are protected by Lemma~\ref{lem:guard}, and the rest of $\partial K$ near the play has $\widetilde W<\eta_0$. For small $\varepsilon$, $\eta$ and $h$ the state stays in $K$ up to $T$.

\paragraph{Step 6: holding (Proposition~\ref{prop:holding})} $\Hset$ and the barrier lines are as before: the barrier is the limit of the same tributary lines, and the sliding values still tend to $+\infty$ at $B^*$, because above $Q_c$ they differ from the old ones by a constant. On $\Hset$ the strategy of Step 5, reversal with the guard as an override, is the strategy of Proposition~\ref{prop:holding}; inside $\mathcal D$ it is the strategy of Step 5. So Proposition~\ref{prop:holding} holds as stated.

\paragraph{Step 7: assembly} As in the proof of Theorem~\ref{thm:value}: Step 4 gives $V_E,V_P\le\widetilde W+\varepsilon$ on $\mathcal D$; Step 5 gives $V_P,V_E\ge T$ for every $T<\widetilde W$; Step 6 gives $+\infty$ on $\Hset$. Lemma~\ref{lem:W}(d) holds unchanged, so the usable part, the apex and $B$ are handled as before: near $B$ only rotation arcs occur, and none of them meets $\Gamma$ (Step 1 and Part 6). Every strategy used reads only past states, so $V_E=V_P=\widetilde W$ on all of $K$. \qed

\section{Numerical details}\label{app:numerics}

\subsection{Solvers and convergence}\label{app:solvers}

\paragraph{Level-set solver} The reach-time equation $\partial_t\zeta=\min\{0,\widetilde H(\x,\nabla\zeta)\}$ is solved on a uniform grid of spacing $h$, starting from the signed distance to $\partial K$, positive inside. The numerical Hamiltonian is the local Lax--Friedrichs flux
\[
\widetilde H\Bigl(\x,\tfrac{\p^++\p^-}{2}\Bigr)+\tfrac12a_x(p_x^+-p_x^-)+\tfrac12a_y(p_y^+-p_y^-),\qquad a_x=\nu+|y|,\quad a_y=\nu+1+|x|,
\]
where $\p^\pm$ are one-sided derivatives and $a_x\ge|\partial_{p_x}\widetilde H|$, $a_y\ge|\partial_{p_y}\widetilde H|$. The high-order solver uses fifth-order WENO one-sided derivatives \citep{jiang2000} with smoothness parameter $\epsilon_W=10^{-6}\max_k v_k^2+10^{-99}$ over the stencil's differences $v_k$ (the floor keeps the weights defined on a flat stencil), and third-order TVD Runge--Kutta steps \citep{shu1988}. The monotone solver uses first-order one-sided differences and forward Euler steps. The time step is $dt=\mathrm{CFL}/\bigl((\nu+y_{\max})/h+(\nu+1+x_{\max})/h\bigr)$, shortened so that the horizon is a whole number of steps, with $\mathrm{CFL}=0.45$ for WENO and $0.9$ for the monotone scheme; for the latter $dt\,(a_x+a_y)/h\le1$, which makes the scheme monotone. The escape time at a node is the first time at which $\zeta<0$ there, interpolated linearly within the step; a node that has not escaped by the horizon is unresolved, not holding.

\paragraph{Convergence} The level-set equation is the Cauchy problem $\partial_t\zeta+F(\x,\nabla\zeta)=0$ on the plane, with $F=-\min\{0,\widetilde H\}$. Since $\min\{0,\cdot\}$ and $\max\{|p_y|,\cdot\}$ are $1$-Lipschitz and $L$ is bilinear in $(\x,\p)$,
\[
|F(\x,\p)-F(\mathbf z,\p)|\le\|\x-\mathbf z\|\,\|\p\|,\qquad |F(\x,\p)-F(\x,\mathbf q)|\le(\nu+1+\|\x\|)\,\|\p-\mathbf q\|,
\]
the structure conditions under which the Cauchy problem has a comparison principle for bounded uniformly continuous sub- and supersolutions \citep[Chapter~III]{bardi1997}. The initial signed distance is Lipschitz, and since $|\partial_\p F|\le\nu+1+\|\x\|$ the problem has finite speed of propagation, so on a bounded region and time interval the unbounded initial data may be replaced by bounded uniformly continuous data without changing the solution there. So the monotone, consistent and stable scheme converges locally uniformly to the viscosity solution \citep{barles1991}, and its arrival times converge wherever $\zeta$ crosses zero with nonzero speed; near sliding arcs and singular curves this need not hold, and there we rely only on the comparisons at fixed points. This result is for the scheme on the whole plane. Our runs use bounded boxes: beyond $x=X_1$ the ghost values are extrapolated linearly, which has a negative coefficient, and the bottom and top rows are pinned (Appendix~\ref{app:impl}); in the holding region the pinned values have the right sign but are not the exact solution. The result does not cover these boundary treatments, so we tested them. We enlarged the three whole-dart boxes, doubling $X_1$, raising the top by $0.4$ and lowering the bottom by $0.1$, and solved again at $h=10^{-3}$ and $5\times10^{-4}$. For $0.6<y<1.1$, the region of the comparison points, the escape times changed by at most $6.5\times10^{-4}$ and $1.0\times10^{-4}$, with median zero; the few nodes whose status changed escape within $10^{-3}$ of the horizon. The high-order solver is a reimplementation of the scheme of \citet{ruiz2026rs}; as a control, it was first run with the Reeds--Shepp Hamiltonian at $(0.9,25^\circ)$ and $h=0.004$, where at the $317$ comparison points of that paper its largest error was $1.0\times10^{-6}$, with no node misclassified.

\subsection{Classical synthesis}\label{app:classical}

\begin{figure}[htbp]
\centering\includegraphics[width=\textwidth]{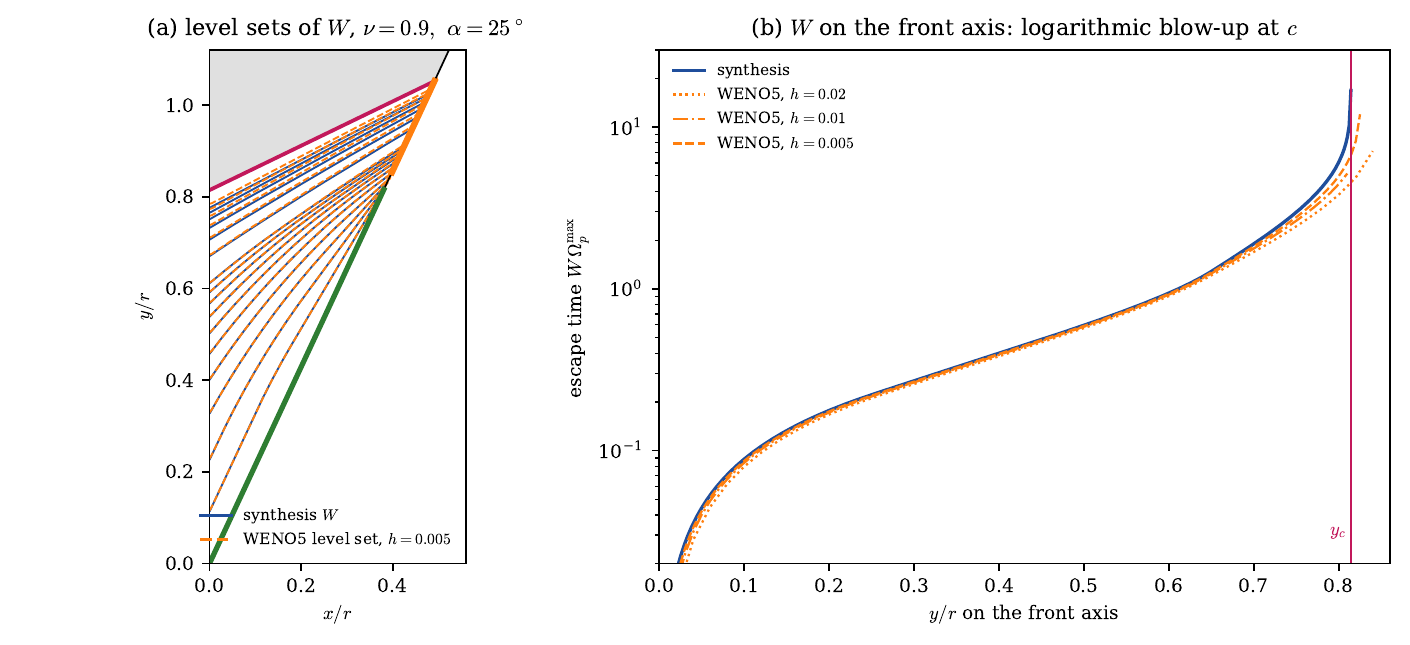}
\caption{(a) Level sets of the synthesized escape time $W$ (solid) and of the WENO5 solution at $h=0.005$ (dashed) in the right half of the dart, for $\nu=0.9$, $\alpha=25^\circ$. (b) $W$ on the front axis against the solver at three grid spacings; the solver converges toward the logarithmic blow-up at $y_c$.}\label{fig:levelsets}
\end{figure}

\paragraph{Whole-cone runs} The runs of Table~\ref{tab:solver} use fixed lattices. For $(0.9,25^\circ)$ the three runs share the box $[-0.7,0.7]\times[-0.05,1.35]$, the horizon $6$ and a lattice of spacing $0.02$, so every grid is compared at the same nodes; the other rows use a lattice of spacing $0.01$. Nodes within $0.012$ of the rays, the axis or the barrier are left out. An escape node, with $W$ below $0.98$ of the horizon, is misclassified if the solver has not escaped from it by then, and a holding node, beyond the barrier, if the solver has. A holding node that the solver has not left by the horizon is consistent with holding but not certified, and nodes with finite $W$ above $0.98$ of the horizon are censored. No node is misclassified. At $(0.9,25^\circ)$ the largest error on the primaries falls from $3.5\times10^{-3}$ to $9.9\times10^{-4}$ and to $2.0\times10^{-4}$ as $h$ halves twice, with medians below $1.4\times10^{-5}$; at the single grids of the other rows it is at most $3.3\times10^{-3}$. The tributaries converge slowly, because the scheme resolves the sliding boundary only to about first order: the solver approaches the synthesis from below, and in every band of $W$ the median gap shrinks by a factor of $0.55$ to $0.75$ per halving of $h$. Along each tributary the solver's $W-s$ is constant to about $10^{-3}$, and on the front axis the last node the solver reaches moves from $y=0.84$ to $0.82$ as $h$ goes from $0.02$ to $0.005$, toward $y_c=0.8144$. Figure~\ref{fig:levelsets} compares the level sets and the escape time on the front axis.

\paragraph{Closed-loop play on the sliding arc} Because the solver smears the sliding boundary, the sliding arc was also checked in closed loop. The evader's heading and the pursuer's saddle vertex are tabulated from the synthesis; both players hold their controls over steps of length $dt=5\times10^{-4}$; on the nonusable ray the pursuer adds the smallest mix toward rotation that keeps the state in $K$, either reacting to the evader's current control or guarding against every evader control. Against the evader's feedback, the attacks tried were reversal, rotation, the relay of Proposition~\ref{prop:kind}, harder pushing on the ray ($44$ combinations of push strength and band width) and a differential-evolution search over open-loop pursuer controls and time-varying mixes; against the pursuer's feedback, $72$ constant headings, sliding on down to $B$, and a differential-evolution search over open-loop headings. Table~\ref{tab:play} shows that no attack beats $W$ beyond the time-step error, that the pursuer's best response on the ray is the minimal mix, that sliding past $Q_c$ costs the evader the same amount at every tributary point, and that a pursuer that does not react to the evader's current control still reaches $W$, with an error that halves with $dt$.

\begin{table}[htbp]
\centering\small
\caption{Closed-loop play on the sliding arc and its tributaries, $dt=5\times10^{-4}$.}\label{tab:play}
\begin{fittable}\begin{tabular}{ccccccc}
\toprule
$(\nu,\alpha)$ & Points & $W$ range & Best pursuer & Best evader & Non-reacting & Sliding on\\
 & (on tributaries) & & attack $-W$ & attack $-W$ & guard $-W$ & to $B$ $-W$\\
\midrule
$(0.9,25^\circ)$ & 11 (7) & 0.08--3.88 & $\le+1\times10^{-5}$ & $\ge-3.4\times10^{-4}$ & $\ge-5.1\times10^{-3}$ & $+0.078$\\
$(0.7,10^\circ)$ & 12 (6) & 0.01--3.16 & $\le0$ & $\ge-8.9\times10^{-4}$ & $\ge-1.4\times10^{-2}$ & $+0.105$\\
$(1,30^\circ)$ & 9 (3) & 0.04--9.30 & $\le+6\times10^{-5}$ & $\ge-2.5\times10^{-4}$ & $\ge-7.6\times10^{-3}$ & $+0.066$\\
\bottomrule
\end{tabular}\end{fittable}
\end{table}

\paragraph{The layer on the axis} At $(0.9,10^\circ)$, (A) fails and (A$'$) holds, and the rotation-mode stretch of the axis is $0.24\le y\le0.67$. At distances $0.01$ to $0.03$ from the axis along that stretch, the solver matches $\min(W_L,W_R)$ to $1.2\times10^{-5}$, with median $10^{-8}$. Against a relay pursuer, an evader that slides straight down the axis exits $0.021$ earlier than $W$, whatever the start. Against the layer feedback, the earliest exit over $60$ axis attacks at $18$ starts is $0.0046$, $0.0020$ and $0.0009$ earlier than $W$ for $\varepsilon=0.02$, $0.01$ and $0.005$; the synthesis evader's own play attains this while it crosses the layer, and it vanishes with $\varepsilon$.

\subsection{Corrected synthesis}\label{app:corrnum}

\paragraph{High-order solver on boxes} The high-order solver was run on small boxes around the failing band, with mirror symmetry at the axis and the old synthesis imposed on the bottom and top rows; at $h=10^{-3}$ the box solution agrees with a run on the whole cone to a median of $1.2\times10^{-9}$. Unlike the whole-cone runs, these boxes use characteristic information on their boundary rows. In case E the top rows lie where the corrected synthesis is below the old one; imposing the corrected values there instead changes the box solution by at most $1.1\times10^{-11}$ below $y=1.03$, the range of the comparison points. In case S, Table~\ref{tab:corrected} shows that the gap to the corrected synthesis halves with $h$, while the gap to the old synthesis does not; Figure~\ref{fig:check} shows the profiles. At $(0.9,5^\circ)$ the solver's kink moves toward $\Gamma$ under refinement: at $y=0.86$ it lies at $x=0.0175$, $0.0158$ and $0.0154$ for the three grids, against $0.0148$ on $\Gamma$. In the ray case the solver behaves differently. At $(0.85,2^\circ)$ and $(0.9,3^\circ)$, solved at $h=10^{-3}$, $5\times10^{-4}$ and $2.5\times10^{-4}$, it moves from below the corrected synthesis toward it and then past it: at $h=2.5\times10^{-4}$ it lies above $\widetilde W$ in the strip near $J$, by up to $2.8\times10^{-3}$ and $1.7\times10^{-3}$, and there the gap does not shrink. The excess is a near-constant shift. Across the strip at $y=0.86$ for $(0.9,3^\circ)$, $T-\widetilde W$ varies by $7\times10^{-5}$ while $U-\widetilde W$ varies by $1.6\times10^{-2}$; the solver's slope $\partial_xT$ matches $\partial_x\widetilde W$ to $0.4\%$, and its kink sits on $\Gamma$. A plausible mechanism, which we have not confirmed by an analysis of the scheme's truncation error, is the level set crossing the equivocal surface $\Gamma$ (Remark~\ref{rem:equivocal}). Between $\nabla U$ and $\psw$ the Hamiltonian is strictly positive (the kink test of Lemma~\ref{lem:gamma}), so a gradient smeared across $\Gamma$ would slow the front, and the delay grows with the jump $\|\Delta\p\|$. Near $J$ the jump is $2.9$ to $5.3$ in the two ray-case pairs against $0.2$ to $1.2$ in case S, and $H$ at the midpoint of the jump is $0.02$ to $0.06$ against $0.0004$ to $0.01$; the solver's excess follows the same order. Closed-loop play with the exact feedbacks supports this reading (Table~\ref{tab:playE}), although a finite set of opponents cannot prove a minimax statement. From seven starts per pair in the strip and on the ray tributaries, with steps $dt=2\times10^{-4}$, no pursuer we tried holds the corrected evader beyond $\widetilde W$: not the synthesis pursuer, which reaches $\widetilde W$ to within $dt$; not the old synthesis's pursuer, which rotates on the lens below $Q_c$ and lets the evader out up to $0.13$ early; not fixed mixes of reversal and rotation on the strip and the tributaries; and not the pursuer that follows the solver's own gradient, which lets the evader out $1.3\times10^{-3}$ to $7.9\times10^{-3}$ early. Conversely, at $(0.9,3^\circ)$ the synthesis pursuer holds an evader that follows the solver's gradient in the strip to within $1.6\times10^{-4}$ of $\widetilde W$, down from $5\times10^{-4}$ at $dt=4\times10^{-4}$. The solver's excess is therefore not realized by any strategy we tried, and the closed-loop results support Theorem~\ref{thm:corrected} in case E. 

\begin{table}[htbp]
\centering\small
\caption{Corrected synthesis against the level-set solver: largest gaps.}\label{tab:corrected}
\begin{fittable}\begin{tabular}{ccccccc}
\toprule
$(\nu,\alpha)$ & region & $h$ & to corrected & to old\\
\midrule
$(0.9,5^\circ)$ & strip & $10^{-3}$ & $1.7\times10^{-3}$ & $4.9\times10^{-3}$\\
 & & $5\times10^{-4}$ & $9.0\times10^{-4}$ & $5.3\times10^{-3}$\\
 & & $2.5\times10^{-4}$ & $4.6\times10^{-4}$ & $4.9\times10^{-3}$\\
 & axis & $10^{-3}$ & $2.7\times10^{-3}$ & $6.9\times10^{-3}$\\
 & & $5\times10^{-4}$ & $1.9\times10^{-3}$ & $6.6\times10^{-3}$\\
 & & $2.5\times10^{-4}$ & $9.7\times10^{-4}$ & $5.9\times10^{-3}$\\
$(0.95,7^\circ)$ & strip & $10^{-3}$ & $1.7\times10^{-3}$ & $2.5\times10^{-3}$\\
 & & $5\times10^{-4}$ & $2.4\times10^{-4}$ & $1.0\times10^{-3}$\\
 & axis & $10^{-3}$ & $3.0\times10^{-3}$ & $3.9\times10^{-3}$\\
 & & $5\times10^{-4}$ & $9.5\times10^{-4}$ & $1.9\times10^{-3}$\\
$(0.85,2^\circ)$ & $J$ to $E$ & $10^{-3}$ & $3.4\times10^{-3}$ & $4.5\times10^{-2}$\\
 & & $5\times10^{-4}$ & $2.4\times10^{-3}$ & $4.3\times10^{-2}$\\
 & & $2.5\times10^{-4}$ & $2.6\times10^{-3}$ & $4.2\times10^{-2}$\\
 & above $E$ & $10^{-3}$ & $7.7\times10^{-3}$ & $4.0\times10^{-2}$\\
 & & $5\times10^{-4}$ & $3.0\times10^{-3}$ & $3.7\times10^{-2}$\\
 & & $2.5\times10^{-4}$ & $6.9\times10^{-4}$ & $3.4\times10^{-2}$\\
$(0.9,3^\circ)$ & $J$ to $E$ & $10^{-3}$ & $3.8\times10^{-3}$ & $2.7\times10^{-2}$\\
 & & $5\times10^{-4}$ & $1.6\times10^{-3}$ & $2.5\times10^{-2}$\\
 & & $2.5\times10^{-4}$ & $1.4\times10^{-3}$ & $2.5\times10^{-2}$\\
 & above $E$ & $10^{-3}$ & $5.9\times10^{-3}$ & $1.6\times10^{-2}$\\
 & & $5\times10^{-4}$ & $2.7\times10^{-3}$ & $1.3\times10^{-2}$\\
 & & $2.5\times10^{-4}$ & $9.8\times10^{-4}$ & $1.2\times10^{-2}$\\
\bottomrule
\end{tabular}\end{fittable}
\end{table}

\begin{table}[htbp]\centering\small
\caption{Closed-loop play in the ray case: the largest (escape time $-\ \widetilde W$) of the corrected evader over seven starts in the strip and on the ray tributaries, for each pursuer; $dt=2\times10^{-4}$. Mix $\theta$: reversal and rotation in proportion $1-\theta:\theta$ on the strip and the tributaries, rotation elsewhere. Greedy: the diamond vertex that maximizes $\nabla T\cdot w_a$, $T$ the solver at $h=2.5\times10^{-4}$. All pursuers keep the state in $K$ on the nonusable ray.}\label{tab:playE}
\begin{fittable}\begin{tabular}{@{}lcccccc@{}}\toprule
$(\nu,\alpha)$ & synthesis & old synthesis & mix $0.1$ & mix $0.3$ & mix $0.6$ & greedy\\\midrule
$(0.9,3^\circ)$ & $-4.6\times10^{-6}$ & $-1.8\times10^{-2}$ & $-3.3\times10^{-5}$ & $-3.1\times10^{-5}$ & $-4.2\times10^{-5}$ & $-1.3\times10^{-3}$\\
$(0.85,2^\circ)$ & $-1.0\times10^{-5}$ & $-2.4\times10^{-2}$ & $-1.3\times10^{-4}$ & $-5.9\times10^{-5}$ & $-3.6\times10^{-5}$ & $-4.8\times10^{-3}$\\\bottomrule
\end{tabular}\end{fittable}\end{table}

\paragraph{Monotone scheme} The box runs use $h=10^{-3}$, $5\times10^{-4}$, $2.5\times10^{-4}$ and $1.25\times10^{-4}$, and the whole-dart runs the first three. Ratios of successive differences lie between $1.82$ and $1.88$ on the boxes and between $1.77$ and $2.03$ on the whole dart, and at the finest box grid the errors are still $4.9\times10^{-3}$ to $2.6\times10^{-2}$. Extrapolated from the first three box grids instead of the last three, the limits lie between $3.1\times10^{-3}$ below and $1.7\times10^{-3}$ above $\widetilde W$, within $2.7\times10^{-3}$ of the values in Table~\ref{tab:mono}. At the comparison points the whole-dart and box runs differ by at most $4.9\times10^{-3}$, $2.2\times10^{-3}$ and $9\times10^{-4}$ on the three grids. Node by node, below the comparison height, the median difference is below $10^{-6}$; the largest, $1.8\times10^{-3}$ to $1.1\times10^{-2}$ at $h=2.5\times10^{-4}$, sit at the top of that region, where the escape time approaches the box's horizon, and they also shrink at about first order. The $122$ nodes at $(0.85,2^\circ)$ where one run escapes before the horizon and the other does not lie there too, with escape times within $10^{-4}$ of the horizon.

\paragraph{Closed forms} On the points of 17 parameter pairs across the regime $\alpha<\alpha^*(\nu)$, the closed forms used in Lemma~\ref{lem:gamma} agree with the constructed $\Gamma$ to $10^{-13}$, the smallest value of $d\bar y/d\xi$ is $0.50$, and the margin in \eqref{eq:star} is at least $1.08$.

\subsection{Implementation}\label{app:impl}

\paragraph{Domains and boundaries} Whole-cone runs use three ghost cells on each side, filled by linear extrapolation; the boxes contain the dart with a margin, and their horizons are $6$ for $(0.9,25^\circ)$ in Table~\ref{tab:solver} (box $[-0.7,0.7]\times[-0.05,1.35]$), $8$ for $(0.7,10^\circ)$ and $(0.5,20^\circ)$, and $25$ for $(1,30^\circ)$. The boxes for the corrected synthesis are $[0,X_1]\times[Y_0,Y_1]$ with mirror symmetry at $x=0$ (ghost values reflected), linear extrapolation at $x=X_1$, outside $K$, and three rows at the bottom and three at the top, with their ghost rows, set to $\zeta=0.2\,(W_b-t)$, where $W_b$ is the old synthesis, or the signed distance outside $K$. The whole-dart monotone runs use $[0,0.16]\times[-0.05,1.78]$ for $(0.9,5^\circ)$, $[0,0.102]\times[-0.05,1.9]$ for $(0.9,3^\circ)$ and $[0,0.058]\times[-0.05,1.56]$ for $(0.85,2^\circ)$, with mirror symmetry at $x=0$ and the three bottom and top rows held at the signed distance. Below the apex this is the exterior of $K$, and above the height of $B^*$ the cone lies in the holding region, where the state never escapes; so these runs use no data from either synthesis. The boxes for the corrected synthesis are $[0,0.09]\times[0.55,1.02]$ with horizon $1.05$ for $(0.9,5^\circ)$, $[0,0.125]\times[0.58,0.98]$ with horizon $1$ for $(0.95,7^\circ)$, $[0,0.038]\times[0.61,1.05]$ with horizon $1.1$ for $(0.85,2^\circ)$ and $[0,0.058]\times[0.64,1.08]$ with horizon $1.2$ for $(0.9,3^\circ)$.

\paragraph{Evaluating the syntheses} Characteristic labels are found by scanning for sign changes on grids of $600$ to $1200$ points and refining with Brent's method; the rotation-arc time is solved to $10^{-15}$. $\Gamma$ is integrated with fourth-order Runge--Kutta steps of arclength $2\times10^{-5}$ ($10^{-5}$ for the end-point checks), from $J$, found by a $2\times10^5$-point scan and Brent's method, until it leaves the cone (case E) or until $\|\Delta\p\|<10^{-4}$ or $\Delta\p$ reverses (case S). Comparison points: Table~\ref{tab:solver} uses the lattice nodes described in Appendix~\ref{app:classical}; Table~\ref{tab:corrected} uses, in case S, the fixed lattice $x\in\{0,0.002,\dots,0.068\}$, $y\in\{y_e-0.04,y_e-0.035,\dots\}$ up to $\min(y_{\rm top}+0.04,1)$, at least $0.003$ inside the ray, split into the axis ($x=0$) and the strip; in case E, at heights $y=y_e-0.03,\,y_e-0.02,\dots$ up to $1.02$, the nodes nearest to $x=f\,y\tan\alpha$ with $f=0.1,0.3,0.5,0.7,0.9$, more than three cells from the axis and the ray; in both, nodes beyond $0.95$ of the horizon are left out; Figure~\ref{fig:check}(b) uses the fixed distance $0.002$ inside the ray, by bilinear interpolation.

\paragraph{Closed-loop play} Plays use Heun steps with controls frozen over each step, and the exit time is interpolated within the step. On the nonusable ray the pursuer replaces its control, when the state is within $4\,dt(\nu+2)$ of the ray, by the smallest mix toward rotation on the diamond's edge that keeps the state at least $5\,dt^2(1+\nu)^2$ inside, computed either from the evader's current control or against every evader control. In Table~\ref{tab:play}, the differential-evolution searches \citep{storn1997}, as implemented in SciPy \citep{virtanen2020}, optimize piecewise-constant open-loop controls on $16$ pieces, with population $15$ times the dimension, mutation in $[0.4,0.9]$, recombination $0.7$, no polishing, $100$ generations (seed $1$) for the open-loop attacks, searched at $dt=2\times10^{-3}$ and replayed at $dt=5\times10^{-4}$, and $60$ generations (seed $4$) for the time-varying mixes, at $dt=10^{-3}$. In Table~\ref{tab:playE} the feedbacks are exact: the evader's control is computed at every step from the source of the line or the arc through the state, and the greedy pursuer uses central differences of the solver's escape time, bilinearly interpolated. The starts are, with $y_J=y_e$ and $y_E$ the height of $E$, the points $(f\,x_\Gamma(y),y)$ for $(f,y)=(0.5,y_J+0.04)$, $(0.5,y_J+0.07)$, $(0.9,y_J+0.07)$, $(0.5,y_J+0.11)$, and $(f\,y\tan\alpha,y)$ for $(f,y)=(0.3,y_E+0.03)$, $(0.7,y_E+0.03)$, $(0.5,y_E+0.06)$.

\paragraph{Code} The solver, the evaluation of both syntheses, the checks of Lemma~\ref{lem:gamma} and of Remark~\ref{rem:equivocal}, the closed-loop plays and the scripts for every table and figure are available from the author.

\end{document}